\documentclass[10pt]{article}
  \usepackage{qwer}
  \titleformat{\paragraph}[runin]{\normalfont\normalsize\bfseries}{}{0pt}{}
  \usepackage[utf8]{inputenc}
\usepackage{inconsolata}
\usepackage{graphicx}
\usepackage{booktabs}
\usepackage{multirow}
\usepackage{array}
\usepackage{xcolor}
\usepackage{tikz}
\usetikzlibrary{positioning,arrows.meta,fit,backgrounds}

\newsavebox{\restablebox}
\newif\ifrestablestretch
\restablestretchfalse\makeatletter
\newcommand{\rt@stretch}{%
  \expandafter\let\expandafter\rt@tabstar\csname tabular*\endcsname
  \expandafter\let\expandafter\rt@endtabstar\csname endtabular*\endcsname
  \renewenvironment{tabular}[1]{\rt@tabstar{\linewidth}{@{\extracolsep{\fill}}##1}}{\rt@endtabstar}}
\newcommand{\restable}[1]{%
  \sbox{\restablebox}{#1\unskip}%
  \ifrestablestretch\ifdim\linewidth>\columnwidth\ifdim\wd\restablebox<\dimexpr\linewidth-1pt\relax
    \sbox{\restablebox}{\rt@stretch#1\unskip}\fi\fi\fi
  \ifdim\wd\restablebox>\linewidth
    \typeout{RESTABLE SHRUNK}\resizebox{\linewidth}{!}{\usebox{\restablebox}}\else\usebox{\restablebox}\fi}
\makeatother
\newcommand{\drawN}{313}

\newcommand{\drawCmeanPct}{\ensuremath{+74\%}}

\newcommand{\drawCciPct}{[\ensuremath{+56\%}, \ensuremath{+96\%}]}
\newcommand{\drawSDself}{0.097}

\newcommand{\cellSEself}{0.027}

\newcommand{\floorSamp}{0.015}

\newcommand{\aimeGctir}{\ensuremath{+11.5\%}}
\newcommand{\aimeGci}{[\ensuremath{+0.5\%}, \ensuremath{+23.1\%}]}
\newcommand{\aimeSctir}{\ensuremath{-2.5\%}}
\newcommand{\aimeSci}{[\ensuremath{-10.8\%}, \ensuremath{+6.4\%}]}

\newcommand{\aimeN}{30}

\newcommand{\mathHardN}{232}
\newcommand{\bfTokMath}{6.4k}
\newcommand{\bfTokAime}{20.6k}

\expandafter\def\csname rsv@aime_greedy-bf-acc\endcsname{\ensuremath{78.3}}
\expandafter\def\csname rsv@aime_greedy-gap-dacc\endcsname{$-$55.0}
\expandafter\def\csname rsv@aime_greedy-n\endcsname{\ensuremath{6}}
\expandafter\def\csname rsv@aime_greedy-self-acc\endcsname{\ensuremath{65.0}}
\expandafter\def\csname rsv@aime_greedy-self-dacc\endcsname{$-$13.3}
\expandafter\def\csname rsv@aime_greedy-self-dloss\endcsname{\ensuremath{13.3}}
\expandafter\def\csname rsv@aime_greedy-wiki-acc\endcsname{\ensuremath{10.0}}
\expandafter\def\csname rsv@aime_greedy-wiki-dacc\endcsname{$-$68.3}
\expandafter\def\csname rsv@aime_greedy-wiki-dloss\endcsname{\ensuremath{68.3}}
\expandafter\def\csname rsv@aime_samp-bf-acc\endcsname{\ensuremath{76.7}}
\expandafter\def\csname rsv@aime_samp-gap-dacc\endcsname{$-$50.4}
\expandafter\def\csname rsv@aime_samp-n\endcsname{\ensuremath{11}}
\expandafter\def\csname rsv@aime_samp-self-acc\endcsname{\ensuremath{62.5}}
\expandafter\def\csname rsv@aime_samp-self-dacc\endcsname{$-$14.2}
\expandafter\def\csname rsv@aime_samp-self-dloss\endcsname{\ensuremath{14.2}}
\expandafter\def\csname rsv@aime_samp-wiki-acc\endcsname{\ensuremath{12.1}}
\expandafter\def\csname rsv@aime_samp-wiki-dacc\endcsname{$-$64.6}
\expandafter\def\csname rsv@aime_samp-wiki-dloss\endcsname{\ensuremath{64.6}}
\expandafter\def\csname rsv@aimetr-bf-inb\endcsname{\ensuremath{12}}
\expandafter\def\csname rsv@aimetr-bf-inbclosed\endcsname{\ensuremath{12}}
\expandafter\def\csname rsv@aimetr-bf-inbmed\endcsname{\ensuremath{26.2}k}
\expandafter\def\csname rsv@aimetr-bf-tok\endcsname{\ensuremath{20.6}k}
\expandafter\def\csname rsv@aimetr-bf-trunc\endcsname{\ensuremath{18.3\%}}
\expandafter\def\csname rsv@aimetr-bf-wrong\endcsname{\ensuremath{56}}
\expandafter\def\csname rsv@aimetr-bf-wrongtr\endcsname{\ensuremath{44}}
\expandafter\def\csname rsv@aimetr-self-inb\endcsname{\ensuremath{66}}
\expandafter\def\csname rsv@aimetr-self-inbclosed\endcsname{\ensuremath{66}}
\expandafter\def\csname rsv@aimetr-self-inbmed\endcsname{\ensuremath{25.5}k}
\expandafter\def\csname rsv@aimetr-self-tok\endcsname{\ensuremath{19.3}k}
\expandafter\def\csname rsv@aimetr-self-trunc\endcsname{\ensuremath{10.0\%}}
\expandafter\def\csname rsv@aimetr-self-wrong\endcsname{\ensuremath{90}}
\expandafter\def\csname rsv@aimetr-self-wrongtr\endcsname{\ensuremath{24}}
\expandafter\def\csname rsv@aimetr-wiki-inb\endcsname{\ensuremath{203}}
\expandafter\def\csname rsv@aimetr-wiki-inbclosed\endcsname{\ensuremath{203}}
\expandafter\def\csname rsv@aimetr-wiki-inbmed\endcsname{\ensuremath{20.8}k}
\expandafter\def\csname rsv@aimetr-wiki-tok\endcsname{\ensuremath{20.6}k}
\expandafter\def\csname rsv@aimetr-wiki-trunc\endcsname{\ensuremath{3.3\%}}
\expandafter\def\csname rsv@aimetr-wiki-wrong\endcsname{\ensuremath{211}}
\expandafter\def\csname rsv@aimetr-wiki-wrongtr\endcsname{\ensuremath{8}}
\expandafter\def\csname rsv@b-gpqa-selfg-ctir\endcsname{\ensuremath{+10.3\%}}
\expandafter\def\csname rsv@b-gpqa-selfg-len\endcsname{\ensuremath{+21.3\%}}
\expandafter\def\csname rsv@b-gpqa-selfs-ctir\endcsname{\ensuremath{+8.8\%}}
\expandafter\def\csname rsv@b-gpqa-selfs-len\endcsname{\ensuremath{+14.5\%}}
\expandafter\def\csname rsv@b-gpqa-wikig-ctir\endcsname{\ensuremath{+75.5\%}}
\expandafter\def\csname rsv@b-gpqa-wikig-len\endcsname{\ensuremath{+49.0\%}}
\expandafter\def\csname rsv@b-gpqa-wikis-ctir\endcsname{\ensuremath{+37.9\%}}
\expandafter\def\csname rsv@b-gpqa-wikis-len\endcsname{\ensuremath{+37.3\%}}
\expandafter\def\csname rsv@b-gsm8k-selfg-ctir\endcsname{\ensuremath{+42.6\%}}
\expandafter\def\csname rsv@b-gsm8k-selfg-len\endcsname{\ensuremath{+43.2\%}}
\expandafter\def\csname rsv@b-gsm8k-selfs-ctir\endcsname{\ensuremath{+42.1\%}}
\expandafter\def\csname rsv@b-gsm8k-selfs-len\endcsname{\ensuremath{+44.6\%}}
\expandafter\def\csname rsv@b-gsm8k-wikig-ctir\endcsname{\ensuremath{+118.4\%}}
\expandafter\def\csname rsv@b-gsm8k-wikig-len\endcsname{\ensuremath{+102.8\%}}
\expandafter\def\csname rsv@b-gsm8k-wikis-ctir\endcsname{\ensuremath{+94.9\%}}
\expandafter\def\csname rsv@b-gsm8k-wikis-len\endcsname{\ensuremath{+100.3\%}}
\expandafter\def\csname rsv@byk-ci1\endcsname{\ensuremath{[+14.0, +57.3\%]}}
\expandafter\def\csname rsv@byk-ci2\endcsname{\ensuremath{[+23.3, +88.4\%]}}
\expandafter\def\csname rsv@byk-ci3\endcsname{\ensuremath{[+69.2, +109.0\%]}}
\expandafter\def\csname rsv@byk-ci4\endcsname{\ensuremath{[+45.9, +103.4\%]}}
\expandafter\def\csname rsv@byk-ci5\endcsname{\ensuremath{[+56.4, +83.3\%]}}
\expandafter\def\csname rsv@byk-len1\endcsname{\ensuremath{+34.4\%}}
\expandafter\def\csname rsv@byk-len2\endcsname{\ensuremath{+49.6\%}}
\expandafter\def\csname rsv@byk-len3\endcsname{\ensuremath{+86.8\%}}
\expandafter\def\csname rsv@byk-len4\endcsname{\ensuremath{+72.2\%}}
\expandafter\def\csname rsv@byk-len5\endcsname{\ensuremath{+69.3\%}}
\expandafter\def\csname rsv@byk-max\endcsname{\ensuremath{+87\%}}
\expandafter\def\csname rsv@byk-min\endcsname{\ensuremath{+34\%}}
\expandafter\def\csname rsv@byk-n0\endcsname{\ensuremath{35}}
\expandafter\def\csname rsv@byk-n1\endcsname{\ensuremath{25}}
\expandafter\def\csname rsv@byk-n2\endcsname{\ensuremath{19}}
\expandafter\def\csname rsv@byk-n3\endcsname{\ensuremath{38}}
\expandafter\def\csname rsv@byk-n4\endcsname{\ensuremath{58}}
\expandafter\def\csname rsv@byk-n5\endcsname{\ensuremath{314}}
\expandafter\def\csname rsv@cs-bfall-n\endcsname{\ensuremath{489}}
\expandafter\def\csname rsv@cs-bfall-tok\endcsname{\ensuremath{6.1}k}
\expandafter\def\csname rsv@cs-both-bf-tok\endcsname{\ensuremath{4.0}k}
\expandafter\def\csname rsv@cs-both-n\endcsname{\ensuremath{313}}
\expandafter\def\csname rsv@cs-both-self-ci\endcsname{[$-$11.5, +5.9\%]}
\expandafter\def\csname rsv@cs-both-self-len\endcsname{$-$2.9\%}
\expandafter\def\csname rsv@cs-selfonly-bf-tok\endcsname{\ensuremath{5.5}k}
\expandafter\def\csname rsv@cs-selfonly-n\endcsname{\ensuremath{458}}
\expandafter\def\csname rsv@cs-selfonly-self-ci\endcsname{[$-$5.3, +10.9\%]}
\expandafter\def\csname rsv@cs-selfonly-self-len\endcsname{\ensuremath{+2.9\%}}
\expandafter\def\csname rsv@drawC-max-pct\endcsname{\ensuremath{+102\%}}
\expandafter\def\csname rsv@drawC-min-pct\endcsname{\ensuremath{+50\%}}
\expandafter\def\csname rsv@draws-self-max\endcsname{\ensuremath{+5.2\%}}
\expandafter\def\csname rsv@draws-self-mean\endcsname{$-$2.9\%}
\expandafter\def\csname rsv@draws-self-min\endcsname{$-$15.3\%}
\expandafter\def\csname rsv@draws-wiki-max\endcsname{\ensuremath{+84.6\%}}
\expandafter\def\csname rsv@draws-wiki-mean\endcsname{\ensuremath{+68.9\%}}
\expandafter\def\csname rsv@draws-wiki-min\endcsname{\ensuremath{+58.3\%}}
\expandafter\def\csname rsv@e1-n\endcsname{\ensuremath{288}}
\expandafter\def\csname rsv@e1g-human-acc\endcsname{\ensuremath{93.2}}
\expandafter\def\csname rsv@e1g-human-len\endcsname{\ensuremath{+116.6\%}}
\expandafter\def\csname rsv@e1g-human-trunc\endcsname{\ensuremath{0.1}}
\expandafter\def\csname rsv@e1g-n\endcsname{\ensuremath{1{,}109}}
\expandafter\def\csname rsv@e1g-r1self-gap\endcsname{\ensuremath{15}}
\expandafter\def\csname rsv@e1g-r1trace-acc\endcsname{\ensuremath{93.6}}
\expandafter\def\csname rsv@e1g-r1trace-len\endcsname{\ensuremath{+68.4\%}}
\expandafter\def\csname rsv@e1g-r1trace-trunc\endcsname{\ensuremath{0.1}}
\expandafter\def\csname rsv@e1g-self-acc\endcsname{\ensuremath{93.4}}
\expandafter\def\csname rsv@e1g-self-len\endcsname{\ensuremath{+46.1\%}}
\expandafter\def\csname rsv@e1g-self-trunc\endcsname{\ensuremath{0.0}}
\expandafter\def\csname rsv@e1g-selfchat-acc\endcsname{\ensuremath{93.0}}
\expandafter\def\csname rsv@e1g-selfchat-len\endcsname{\ensuremath{+208.6\%}}
\expandafter\def\csname rsv@e1g-selfchat-trunc\endcsname{\ensuremath{0.0}}
\expandafter\def\csname rsv@e1g-wiki-acc\endcsname{\ensuremath{92.0}}
\expandafter\def\csname rsv@e1g-wiki-len\endcsname{\ensuremath{+105.5\%}}
\expandafter\def\csname rsv@e1g-wiki-trunc\endcsname{\ensuremath{0.0}}
\expandafter\def\csname rsv@e1g-wikithink-acc\endcsname{\ensuremath{91.3}}
\expandafter\def\csname rsv@e1g-wikithink-len\endcsname{\ensuremath{+140.3\%}}
\expandafter\def\csname rsv@e1g-wikithink-trunc\endcsname{\ensuremath{0.0}}
\expandafter\def\csname rsv@e2x2-content\endcsname{$-$33.8\%}
\expandafter\def\csname rsv@e2x2-content-ci\endcsname{[$-$36.8, $-$30.6\%]}
\expandafter\def\csname rsv@e2x2-format\endcsname{$-$9.0\%}
\expandafter\def\csname rsv@e2x2-format-ci\endcsname{[$-$12.0, $-$6.0\%]}
\expandafter\def\csname rsv@e2x2-interaction\endcsname{$-$17.8\%}
\expandafter\def\csname rsv@e2x2-interaction-ci\endcsname{[$-$21.8, $-$13.7\%]}
\expandafter\def\csname rsv@gC-d0\endcsname{\ensuremath{+93.3\%}}
\expandafter\def\csname rsv@gC-d1\endcsname{\ensuremath{+72.4\%}}
\expandafter\def\csname rsv@gC-d2\endcsname{\ensuremath{+79.5\%}}
\expandafter\def\csname rsv@gCgreedy-d0\endcsname{\ensuremath{+93.5\%}}
\expandafter\def\csname rsv@gCgreedy-d1\endcsname{\ensuremath{+70.5\%}}
\expandafter\def\csname rsv@gCgreedy-d2\endcsname{\ensuremath{+83.4\%}}
\expandafter\def\csname rsv@gD-d0\endcsname{$-$0.4\%}
\expandafter\def\csname rsv@gD-d1\endcsname{$-$2.4\%}
\expandafter\def\csname rsv@gD-d2\endcsname{$-$3.3\%}
\expandafter\def\csname rsv@gI-d0\endcsname{\ensuremath{+0.5\%}}
\expandafter\def\csname rsv@gI-d1\endcsname{$-$2.2\%}
\expandafter\def\csname rsv@gI-d2\endcsname{$-$1.1\%}
\expandafter\def\csname rsv@gateph-bigfail\endcsname{\ensuremath{4}}
\expandafter\def\csname rsv@gateph-bign\endcsname{\ensuremath{5}}
\expandafter\def\csname rsv@gateph-lmax\endcsname{\ensuremath{+28.9\%}}
\expandafter\def\csname rsv@gateph-lmin\endcsname{$-$8.2\%}
\expandafter\def\csname rsv@gateph-n\endcsname{\ensuremath{11}}
\expandafter\def\csname rsv@gpqa-n\endcsname{\ensuremath{93}}
\expandafter\def\csname rsv@gpqa-one-bf\endcsname{\ensuremath{4\%}}
\expandafter\def\csname rsv@gpqa-one-self\endcsname{\ensuremath{13\%}}
\expandafter\def\csname rsv@gpqa-one-wiki\endcsname{\ensuremath{20\%}}
\expandafter\def\csname rsv@gpqa-sens-C\endcsname{\ensuremath{+18.2\%}}
\expandafter\def\csname rsv@gpqa-sens-C-ci\endcsname{\ensuremath{[+8.7, +28.4\%]}}
\expandafter\def\csname rsv@gpqa-sens-n\endcsname{\ensuremath{86}}
\expandafter\def\csname rsv@gpqa-sens-self\endcsname{\ensuremath{+20.8\%}}
\expandafter\def\csname rsv@gpqa-sens-wiki\endcsname{\ensuremath{+46.0\%}}
\expandafter\def\csname rsv@gpqa_samp-bf-acc\endcsname{\ensuremath{66.8}}
\expandafter\def\csname rsv@gpqa_samp-bf-tok\endcsname{\ensuremath{7.3}k}
\expandafter\def\csname rsv@gpqa_samp-gap-ci\endcsname{\ensuremath{[+9.3, +27.4\%]}}
\expandafter\def\csname rsv@gpqa_samp-gap-dacc\endcsname{$-$11.0}
\expandafter\def\csname rsv@gpqa_samp-gap-len\endcsname{\ensuremath{+18.0\%}}
\expandafter\def\csname rsv@gpqa_samp-n\endcsname{\ensuremath{93}}
\expandafter\def\csname rsv@gpqa_samp-self-acc\endcsname{\ensuremath{49.9}}
\expandafter\def\csname rsv@gpqa_samp-self-ci\endcsname{\ensuremath{[+10.1, +26.4\%]}}
\expandafter\def\csname rsv@gpqa_samp-self-dacc\endcsname{$-$16.9}
\expandafter\def\csname rsv@gpqa_samp-self-dloss\endcsname{\ensuremath{16.9}}
\expandafter\def\csname rsv@gpqa_samp-self-len\endcsname{\ensuremath{+17.9\%}}
\expandafter\def\csname rsv@gpqa_samp-wiki-acc\endcsname{\ensuremath{38.9}}
\expandafter\def\csname rsv@gpqa_samp-wiki-ci\endcsname{\ensuremath{[+26.7, +53.1\%]}}
\expandafter\def\csname rsv@gpqa_samp-wiki-dacc\endcsname{$-$27.9}
\expandafter\def\csname rsv@gpqa_samp-wiki-dloss\endcsname{\ensuremath{27.9}}
\expandafter\def\csname rsv@gpqa_samp-wiki-len\endcsname{\ensuremath{+39.1\%}}
\expandafter\def\csname rsv@gsm8k_samp-bf-acc\endcsname{\ensuremath{95.2}}
\expandafter\def\csname rsv@gsm8k_samp-bf-tok\endcsname{\ensuremath{1.3}k}
\expandafter\def\csname rsv@gsm8k_samp-gap-ci\endcsname{\ensuremath{[+33.3, +44.8\%]}}
\expandafter\def\csname rsv@gsm8k_samp-gap-dacc\endcsname{$-$1.4}
\expandafter\def\csname rsv@gsm8k_samp-gap-len\endcsname{\ensuremath{+39.1\%}}
\expandafter\def\csname rsv@gsm8k_samp-n\endcsname{\ensuremath{1180}}
\expandafter\def\csname rsv@gsm8k_samp-self-acc\endcsname{\ensuremath{93.4}}
\expandafter\def\csname rsv@gsm8k_samp-self-ci\endcsname{\ensuremath{[+39.9, +51.9\%]}}
\expandafter\def\csname rsv@gsm8k_samp-self-dacc\endcsname{$-$1.8}
\expandafter\def\csname rsv@gsm8k_samp-self-dloss\endcsname{\ensuremath{1.8}}
\expandafter\def\csname rsv@gsm8k_samp-self-len\endcsname{\ensuremath{+45.5\%}}
\expandafter\def\csname rsv@gsm8k_samp-wiki-acc\endcsname{\ensuremath{92.0}}
\expandafter\def\csname rsv@gsm8k_samp-wiki-ci\endcsname{\ensuremath{[+95.6, +109.6\%]}}
\expandafter\def\csname rsv@gsm8k_samp-wiki-dacc\endcsname{$-$3.2}
\expandafter\def\csname rsv@gsm8k_samp-wiki-dloss\endcsname{\ensuremath{3.2}}
\expandafter\def\csname rsv@gsm8k_samp-wiki-len\endcsname{\ensuremath{+102.5\%}}
\expandafter\def\csname rsv@h2-q4b-ci\endcsname{\ensuremath{[+0.09, +0.24]}}
\expandafter\def\csname rsv@h2-q4b-dL\endcsname{\ensuremath{+0.17}}
\expandafter\def\csname rsv@h2-q4b-n\endcsname{\ensuremath{38}}
\expandafter\def\csname rsv@h2-r1q7-ci\endcsname{[$-$0.30, +0.36]}
\expandafter\def\csname rsv@h2-r1q7-dL\endcsname{\ensuremath{+0.05}}
\expandafter\def\csname rsv@h2-r1q7-n\endcsname{\ensuremath{16}}
\expandafter\def\csname rsv@lC-d0-n\endcsname{\ensuremath{0}}
\expandafter\def\csname rsv@lC-d1\endcsname{\ensuremath{+69.8\%}}
\expandafter\def\csname rsv@lC-d1-ci\endcsname{\ensuremath{[+4.1, +226.7\%]}}
\expandafter\def\csname rsv@lC-d1-n\endcsname{\ensuremath{8}}
\expandafter\def\csname rsv@lC-self-acc\endcsname{\ensuremath{51.8}}
\expandafter\def\csname rsv@lC-self-len\endcsname{\ensuremath{+7.1\%}}
\expandafter\def\csname rsv@lC-self-n\endcsname{\ensuremath{238}}
\expandafter\def\csname rsv@lC-self-trunc\endcsname{\ensuremath{49}}
\expandafter\def\csname rsv@lC-selfs1-acc\endcsname{\ensuremath{46.4}}
\expandafter\def\csname rsv@lC-selfs1-len\endcsname{$-$4.3\%}
\expandafter\def\csname rsv@lC-selfs1-n\endcsname{\ensuremath{219}}
\expandafter\def\csname rsv@lC-selfs1-trunc\endcsname{\ensuremath{44}}
\expandafter\def\csname rsv@lC-wiki-acc\endcsname{\ensuremath{0.0}}
\expandafter\def\csname rsv@lC-wiki-n\endcsname{\ensuremath{0}}
\expandafter\def\csname rsv@lC-wiki-trunc\endcsname{\ensuremath{495}}
\expandafter\def\csname rsv@lC-wikis1-acc\endcsname{\ensuremath{1.6}}
\expandafter\def\csname rsv@lC-wikis1-len\endcsname{$-$9.8\%}
\expandafter\def\csname rsv@lC-wikis1-n\endcsname{\ensuremath{8}}
\expandafter\def\csname rsv@lC-wikis1-trunc\endcsname{\ensuremath{118}}
\expandafter\def\csname rsv@level1-bf-acc\endcsname{\ensuremath{100.0}}
\expandafter\def\csname rsv@level1-bf-tok\endcsname{\ensuremath{1.8}k}
\expandafter\def\csname rsv@level1-gap-ci\endcsname{\ensuremath{[+80.0, +160.4\%]}}
\expandafter\def\csname rsv@level1-gap-dacc\endcsname{$-$2.8}
\expandafter\def\csname rsv@level1-gap-len\endcsname{\ensuremath{+118.7\%}}
\expandafter\def\csname rsv@level1-n\endcsname{\ensuremath{37}}
\expandafter\def\csname rsv@level1-self-acc\endcsname{\ensuremath{98.1}}
\expandafter\def\csname rsv@level1-self-ci\endcsname{[$-$21.6, +10.7\%]}
\expandafter\def\csname rsv@level1-self-dacc\endcsname{$-$1.9}
\expandafter\def\csname rsv@level1-self-dloss\endcsname{\ensuremath{1.9}}
\expandafter\def\csname rsv@level1-self-len\endcsname{$-$7.4\%}
\expandafter\def\csname rsv@level1-wiki-acc\endcsname{\ensuremath{95.3}}
\expandafter\def\csname rsv@level1-wiki-ci\endcsname{\ensuremath{[+63.6, +150.2\%]}}
\expandafter\def\csname rsv@level1-wiki-dacc\endcsname{$-$4.7}
\expandafter\def\csname rsv@level1-wiki-dloss\endcsname{\ensuremath{4.7}}
\expandafter\def\csname rsv@level1-wiki-len\endcsname{\ensuremath{+102.4\%}}
\expandafter\def\csname rsv@level2-bf-acc\endcsname{\ensuremath{100.0}}
\expandafter\def\csname rsv@level2-bf-tok\endcsname{\ensuremath{2.6}k}
\expandafter\def\csname rsv@level2-gap-ci\endcsname{\ensuremath{[+55.0, +111.8\%]}}
\expandafter\def\csname rsv@level2-gap-dacc\endcsname{$-$4.9}
\expandafter\def\csname rsv@level2-gap-len\endcsname{\ensuremath{+81.0\%}}
\expandafter\def\csname rsv@level2-n\endcsname{\ensuremath{78}}
\expandafter\def\csname rsv@level2-self-acc\endcsname{\ensuremath{99.6}}
\expandafter\def\csname rsv@level2-self-ci\endcsname{[$-$13.9, +19.7\%]}
\expandafter\def\csname rsv@level2-self-dacc\endcsname{$-$0.4}
\expandafter\def\csname rsv@level2-self-dloss\endcsname{\ensuremath{0.4}}
\expandafter\def\csname rsv@level2-self-len\endcsname{\ensuremath{+1.8\%}}
\expandafter\def\csname rsv@level2-wiki-acc\endcsname{\ensuremath{94.7}}
\expandafter\def\csname rsv@level2-wiki-ci\endcsname{\ensuremath{[+61.4, +112.0\%]}}
\expandafter\def\csname rsv@level2-wiki-dacc\endcsname{$-$5.3}
\expandafter\def\csname rsv@level2-wiki-dloss\endcsname{\ensuremath{5.3}}
\expandafter\def\csname rsv@level2-wiki-len\endcsname{\ensuremath{+84.2\%}}
\expandafter\def\csname rsv@level3-bf-acc\endcsname{\ensuremath{99.0}}
\expandafter\def\csname rsv@level3-bf-tok\endcsname{\ensuremath{4.0}k}
\expandafter\def\csname rsv@level3-gap-ci\endcsname{\ensuremath{[+57.9, +107.2\%]}}
\expandafter\def\csname rsv@level3-gap-dacc\endcsname{$-$8.4}
\expandafter\def\csname rsv@level3-gap-len\endcsname{\ensuremath{+80.0\%}}
\expandafter\def\csname rsv@level3-n\endcsname{\ensuremath{80}}
\expandafter\def\csname rsv@level3-self-acc\endcsname{\ensuremath{98.9}}
\expandafter\def\csname rsv@level3-self-ci\endcsname{[$-$14.7, +4.6\%]}
\expandafter\def\csname rsv@level3-self-dacc\endcsname{$-$0.2}
\expandafter\def\csname rsv@level3-self-dloss\endcsname{\ensuremath{0.2}}
\expandafter\def\csname rsv@level3-self-len\endcsname{$-$5.7\%}
\expandafter\def\csname rsv@level3-wiki-acc\endcsname{\ensuremath{90.5}}
\expandafter\def\csname rsv@level3-wiki-ci\endcsname{\ensuremath{[+45.3, +100.9\%]}}
\expandafter\def\csname rsv@level3-wiki-dacc\endcsname{$-$8.6}
\expandafter\def\csname rsv@level3-wiki-dloss\endcsname{\ensuremath{8.6}}
\expandafter\def\csname rsv@level3-wiki-len\endcsname{\ensuremath{+69.8\%}}
\expandafter\def\csname rsv@level4-bf-acc\endcsname{\ensuremath{96.1}}
\expandafter\def\csname rsv@level4-bf-tok\endcsname{\ensuremath{4.7}k}
\expandafter\def\csname rsv@level4-gap-ci\endcsname{\ensuremath{[+45.6, +112.1\%]}}
\expandafter\def\csname rsv@level4-gap-dacc\endcsname{$-$18.8}
\expandafter\def\csname rsv@level4-gap-len\endcsname{\ensuremath{+75.0\%}}
\expandafter\def\csname rsv@level4-n\endcsname{\ensuremath{72}}
\expandafter\def\csname rsv@level4-self-acc\endcsname{\ensuremath{96.4}}
\expandafter\def\csname rsv@level4-self-ci\endcsname{[$-$14.8, +12.9\%]}
\expandafter\def\csname rsv@level4-self-dacc\endcsname{\ensuremath{+0.3}}
\expandafter\def\csname rsv@level4-self-dloss\endcsname{\ensuremath{0.3}}
\expandafter\def\csname rsv@level4-self-len\endcsname{$-$1.8\%}
\expandafter\def\csname rsv@level4-wiki-acc\endcsname{\ensuremath{77.7}}
\expandafter\def\csname rsv@level4-wiki-ci\endcsname{\ensuremath{[+47.6, +100.7\%]}}
\expandafter\def\csname rsv@level4-wiki-dacc\endcsname{$-$18.4}
\expandafter\def\csname rsv@level4-wiki-dloss\endcsname{\ensuremath{18.4}}
\expandafter\def\csname rsv@level4-wiki-len\endcsname{\ensuremath{+71.9\%}}
\expandafter\def\csname rsv@level5-bf-acc\endcsname{\ensuremath{96.3}}
\expandafter\def\csname rsv@level5-bf-tok\endcsname{\ensuremath{6.7}k}
\expandafter\def\csname rsv@level5-gap-ci\endcsname{\ensuremath{[+25.2, +88.8\%]}}
\expandafter\def\csname rsv@level5-gap-dacc\endcsname{$-$33.6}
\expandafter\def\csname rsv@level5-gap-len\endcsname{\ensuremath{+52.5\%}}
\expandafter\def\csname rsv@level5-n\endcsname{\ensuremath{46}}
\expandafter\def\csname rsv@level5-self-acc\endcsname{\ensuremath{91.3}}
\expandafter\def\csname rsv@level5-self-ci\endcsname{[$-$14.9, +8.9\%]}
\expandafter\def\csname rsv@level5-self-dacc\endcsname{$-$4.9}
\expandafter\def\csname rsv@level5-self-dloss\endcsname{\ensuremath{4.9}}
\expandafter\def\csname rsv@level5-self-len\endcsname{$-$3.7\%}
\expandafter\def\csname rsv@level5-wiki-acc\endcsname{\ensuremath{57.8}}
\expandafter\def\csname rsv@level5-wiki-ci\endcsname{\ensuremath{[+18.8, +80.8\%]}}
\expandafter\def\csname rsv@level5-wiki-dacc\endcsname{$-$38.5}
\expandafter\def\csname rsv@level5-wiki-dloss\endcsname{\ensuremath{38.5}}
\expandafter\def\csname rsv@level5-wiki-len\endcsname{\ensuremath{+46.9\%}}
\expandafter\def\csname rsv@m-q3r1_w3-bf-acc\endcsname{\ensuremath{85.4}}
\expandafter\def\csname rsv@m-q3r1_w3-bf-tok\endcsname{\ensuremath{7.9}k}
\expandafter\def\csname rsv@m-q3r1_w3-n\endcsname{\ensuremath{370}}
\expandafter\def\csname rsv@m-q3r1_w3-self-acc\endcsname{\ensuremath{76.0}}
\expandafter\def\csname rsv@m-q3r1_w3-self-ci\endcsname{\ensuremath{[+38.7, +52.0\%]}}
\expandafter\def\csname rsv@m-q3r1_w3-self-dacc\endcsname{$-$9.4}
\expandafter\def\csname rsv@m-q3r1_w3-self-dloss\endcsname{\ensuremath{9.4}}
\expandafter\def\csname rsv@m-q3r1_w3-self-len\endcsname{\ensuremath{+45.1\%}}
\expandafter\def\csname rsv@m-q4b_a3-bf-acc\endcsname{\ensuremath{97.8}}
\expandafter\def\csname rsv@m-q4b_a3-bf-tok\endcsname{\ensuremath{5.1}k}
\expandafter\def\csname rsv@m-q4b_a3-gap-ci\endcsname{[$-$6.2, +3.4\%]}
\expandafter\def\csname rsv@m-q4b_a3-gap-dacc\endcsname{$-$2.6}
\expandafter\def\csname rsv@m-q4b_a3-gap-len\endcsname{$-$1.6\%}
\expandafter\def\csname rsv@m-q4b_a3-n\endcsname{\ensuremath{438}}
\expandafter\def\csname rsv@m-q4b_a3-self-acc\endcsname{\ensuremath{93.2}}
\expandafter\def\csname rsv@m-q4b_a3-self-ci\endcsname{\ensuremath{[+1.8, +12.4\%]}}
\expandafter\def\csname rsv@m-q4b_a3-self-dacc\endcsname{$-$4.6}
\expandafter\def\csname rsv@m-q4b_a3-self-dloss\endcsname{\ensuremath{4.6}}
\expandafter\def\csname rsv@m-q4b_a3-self-len\endcsname{\ensuremath{+7.0\%}}
\expandafter\def\csname rsv@m-q4b_a3-wiki-acc\endcsname{\ensuremath{90.6}}
\expandafter\def\csname rsv@m-q4b_a3-wiki-ci\endcsname{[$-$0.2, +11.1\%]}
\expandafter\def\csname rsv@m-q4b_a3-wiki-dacc\endcsname{$-$7.2}
\expandafter\def\csname rsv@m-q4b_a3-wiki-dloss\endcsname{\ensuremath{7.2}}
\expandafter\def\csname rsv@m-q4b_a3-wiki-len\endcsname{\ensuremath{+5.3\%}}
\expandafter\def\csname rsv@m-q4b_w3-bf-acc\endcsname{\ensuremath{97.8}}
\expandafter\def\csname rsv@m-q4b_w3-bf-tok\endcsname{\ensuremath{4.0}k}
\expandafter\def\csname rsv@m-q4b_w3-gap-ci\endcsname{\ensuremath{[+55.9, +96.0\%]}}
\expandafter\def\csname rsv@m-q4b_w3-gap-dacc\endcsname{$-$16.7}
\expandafter\def\csname rsv@m-q4b_w3-gap-len\endcsname{\ensuremath{+73.9\%}}
\expandafter\def\csname rsv@m-q4b_w3-n\endcsname{\ensuremath{313}}
\expandafter\def\csname rsv@m-q4b_w3-self-acc\endcsname{\ensuremath{96.3}}
\expandafter\def\csname rsv@m-q4b_w3-self-ci\endcsname{[$-$11.5, +5.9\%]}
\expandafter\def\csname rsv@m-q4b_w3-self-dacc\endcsname{$-$1.5}
\expandafter\def\csname rsv@m-q4b_w3-self-dloss\endcsname{\ensuremath{1.5}}
\expandafter\def\csname rsv@m-q4b_w3-self-len\endcsname{$-$2.9\%}
\expandafter\def\csname rsv@m-q4b_w3-wiki-acc\endcsname{\ensuremath{79.6}}
\expandafter\def\csname rsv@m-q4b_w3-wiki-ci\endcsname{\ensuremath{[+54.0, +85.3\%]}}
\expandafter\def\csname rsv@m-q4b_w3-wiki-dacc\endcsname{$-$18.2}
\expandafter\def\csname rsv@m-q4b_w3-wiki-dloss\endcsname{\ensuremath{18.2}}
\expandafter\def\csname rsv@m-q4b_w3-wiki-len\endcsname{\ensuremath{+68.9\%}}
\expandafter\def\csname rsv@m-q4b_w4-bf-acc\endcsname{\ensuremath{97.8}}
\expandafter\def\csname rsv@m-q4b_w4-bf-tok\endcsname{\ensuremath{5.7}k}
\expandafter\def\csname rsv@m-q4b_w4-gap-ci\endcsname{\ensuremath{[+1.1, +8.8\%]}}
\expandafter\def\csname rsv@m-q4b_w4-gap-dacc\endcsname{$-$0.4}
\expandafter\def\csname rsv@m-q4b_w4-gap-len\endcsname{\ensuremath{+4.9\%}}
\expandafter\def\csname rsv@m-q4b_w4-n\endcsname{\ensuremath{471}}
\expandafter\def\csname rsv@m-q4b_w4-self-acc\endcsname{\ensuremath{96.4}}
\expandafter\def\csname rsv@m-q4b_w4-self-ci\endcsname{\ensuremath{[+5.5, +13.1\%]}}
\expandafter\def\csname rsv@m-q4b_w4-self-dacc\endcsname{$-$1.4}
\expandafter\def\csname rsv@m-q4b_w4-self-dloss\endcsname{\ensuremath{1.4}}
\expandafter\def\csname rsv@m-q4b_w4-self-len\endcsname{\ensuremath{+9.1\%}}
\expandafter\def\csname rsv@m-q4b_w4-wiki-acc\endcsname{\ensuremath{96.0}}
\expandafter\def\csname rsv@m-q4b_w4-wiki-ci\endcsname{\ensuremath{[+10.1, +18.9\%]}}
\expandafter\def\csname rsv@m-q4b_w4-wiki-dacc\endcsname{$-$1.8}
\expandafter\def\csname rsv@m-q4b_w4-wiki-dloss\endcsname{\ensuremath{1.8}}
\expandafter\def\csname rsv@m-q4b_w4-wiki-len\endcsname{\ensuremath{+14.4\%}}
\expandafter\def\csname rsv@m-q4h_w3-bf-acc\endcsname{\ensuremath{96.0}}
\expandafter\def\csname rsv@m-q4h_w3-bf-tok\endcsname{\ensuremath{3.6}k}
\expandafter\def\csname rsv@m-q4h_w3-gap-ci\endcsname{\ensuremath{[+126.0, +164.5\%]}}
\expandafter\def\csname rsv@m-q4h_w3-gap-dacc\endcsname{$-$26.0}
\expandafter\def\csname rsv@m-q4h_w3-gap-len\endcsname{\ensuremath{+144.8\%}}
\expandafter\def\csname rsv@m-q4h_w3-n\endcsname{\ensuremath{340}}
\expandafter\def\csname rsv@m-q4h_w3-self-acc\endcsname{\ensuremath{95.0}}
\expandafter\def\csname rsv@m-q4h_w3-self-ci\endcsname{[$-$2.5, +9.7\%]}
\expandafter\def\csname rsv@m-q4h_w3-self-dacc\endcsname{$-$1.0}
\expandafter\def\csname rsv@m-q4h_w3-self-dloss\endcsname{\ensuremath{1.0}}
\expandafter\def\csname rsv@m-q4h_w3-self-len\endcsname{\ensuremath{+3.3\%}}
\expandafter\def\csname rsv@m-q4h_w3-wiki-acc\endcsname{\ensuremath{69.0}}
\expandafter\def\csname rsv@m-q4h_w3-wiki-ci\endcsname{\ensuremath{[+133.6, +173.0\%]}}
\expandafter\def\csname rsv@m-q4h_w3-wiki-dacc\endcsname{$-$27.0}
\expandafter\def\csname rsv@m-q4h_w3-wiki-dloss\endcsname{\ensuremath{27.0}}
\expandafter\def\csname rsv@m-q4h_w3-wiki-len\endcsname{\ensuremath{+152.9\%}}
\expandafter\def\csname rsv@m-r1l8_w3-bf-acc\endcsname{\ensuremath{74.6}}
\expandafter\def\csname rsv@m-r1l8_w3-n\endcsname{\ensuremath{0}}
\expandafter\def\csname rsv@m-r1l8_w3-self-acc\endcsname{\ensuremath{49.1}}
\expandafter\def\csname rsv@m-r1l8_w3-self-dacc\endcsname{$-$25.5}
\expandafter\def\csname rsv@m-r1l8_w3-self-dloss\endcsname{\ensuremath{25.5}}
\expandafter\def\csname rsv@m-r1l8_w3-wiki-acc\endcsname{\ensuremath{0.8}}
\expandafter\def\csname rsv@m-r1l8_w3-wiki-dacc\endcsname{$-$73.8}
\expandafter\def\csname rsv@m-r1l8_w3-wiki-dloss\endcsname{\ensuremath{73.8}}
\expandafter\def\csname rsv@m-r1q1_numina-bf-acc\endcsname{\ensuremath{85.4}}
\expandafter\def\csname rsv@m-r1q1_numina-bf-tok\endcsname{\ensuremath{2.8}k}
\expandafter\def\csname rsv@m-r1q1_numina-n\endcsname{\ensuremath{342}}
\expandafter\def\csname rsv@m-r1q1_numina-self-acc\endcsname{\ensuremath{71.4}}
\expandafter\def\csname rsv@m-r1q1_numina-self-ci\endcsname{[$-$4.4, +19.0\%]}
\expandafter\def\csname rsv@m-r1q1_numina-self-dacc\endcsname{$-$14.0}
\expandafter\def\csname rsv@m-r1q1_numina-self-dloss\endcsname{\ensuremath{14.0}}
\expandafter\def\csname rsv@m-r1q1_numina-self-len\endcsname{\ensuremath{+7.1\%}}
\expandafter\def\csname rsv@m-r1q7_aime-bf-acc\endcsname{\ensuremath{45.4}}
\expandafter\def\csname rsv@m-r1q7_aime-bf-tok\endcsname{\ensuremath{5.7}k}
\expandafter\def\csname rsv@m-r1q7_aime-gap-ci\endcsname{\ensuremath{[+2.6, +46.7\%]}}
\expandafter\def\csname rsv@m-r1q7_aime-gap-dacc\endcsname{$-$9.6}
\expandafter\def\csname rsv@m-r1q7_aime-gap-len\endcsname{\ensuremath{+23.6\%}}
\expandafter\def\csname rsv@m-r1q7_aime-n\endcsname{\ensuremath{21}}
\expandafter\def\csname rsv@m-r1q7_aime-self-acc\endcsname{\ensuremath{37.9}}
\expandafter\def\csname rsv@m-r1q7_aime-self-ci\endcsname{[$-$18.9, +21.3\%]}
\expandafter\def\csname rsv@m-r1q7_aime-self-dacc\endcsname{$-$7.5}
\expandafter\def\csname rsv@m-r1q7_aime-self-dloss\endcsname{\ensuremath{7.5}}
\expandafter\def\csname rsv@m-r1q7_aime-self-len\endcsname{$-$1.6\%}
\expandafter\def\csname rsv@m-r1q7_aime-wiki-acc\endcsname{\ensuremath{28.3}}
\expandafter\def\csname rsv@m-r1q7_aime-wiki-ci\endcsname{[$-$0.6, +46.5\%]}
\expandafter\def\csname rsv@m-r1q7_aime-wiki-dacc\endcsname{$-$17.1}
\expandafter\def\csname rsv@m-r1q7_aime-wiki-dloss\endcsname{\ensuremath{17.1}}
\expandafter\def\csname rsv@m-r1q7_aime-wiki-len\endcsname{\ensuremath{+21.7\%}}
\expandafter\def\csname rsv@m-r1q7_numina-bf-acc\endcsname{\ensuremath{91.8}}
\expandafter\def\csname rsv@m-r1q7_numina-bf-tok\endcsname{\ensuremath{3.1}k}
\expandafter\def\csname rsv@m-r1q7_numina-n\endcsname{\ensuremath{440}}
\expandafter\def\csname rsv@m-r1q7_numina-self-acc\endcsname{\ensuremath{90.8}}
\expandafter\def\csname rsv@m-r1q7_numina-self-ci\endcsname{\ensuremath{[+8.7, +23.2\%]}}
\expandafter\def\csname rsv@m-r1q7_numina-self-dacc\endcsname{$-$1.0}
\expandafter\def\csname rsv@m-r1q7_numina-self-dloss\endcsname{\ensuremath{1.0}}
\expandafter\def\csname rsv@m-r1q7_numina-self-len\endcsname{\ensuremath{+15.5\%}}
\expandafter\def\csname rsv@m-r1q7_w3-bf-acc\endcsname{\ensuremath{91.8}}
\expandafter\def\csname rsv@m-r1q7_w3-bf-tok\endcsname{\ensuremath{2.7}k}
\expandafter\def\csname rsv@m-r1q7_w3-gap-dacc\endcsname{$-$4.5}
\expandafter\def\csname rsv@m-r1q7_w3-gap-len\endcsname{\ensuremath{+13.8\%}}
\expandafter\def\csname rsv@m-r1q7_w3-n\endcsname{\ensuremath{394}}
\expandafter\def\csname rsv@m-r1q7_w3-self-acc\endcsname{\ensuremath{91.5}}
\expandafter\def\csname rsv@m-r1q7_w3-self-ci\endcsname{[$-$0.7, +19.2\%]}
\expandafter\def\csname rsv@m-r1q7_w3-self-dacc\endcsname{$-$0.3}
\expandafter\def\csname rsv@m-r1q7_w3-self-dloss\endcsname{\ensuremath{0.3}}
\expandafter\def\csname rsv@m-r1q7_w3-self-len\endcsname{\ensuremath{+8.4\%}}
\expandafter\def\csname rsv@m-r1q7_w3-wiki-acc\endcsname{\ensuremath{87.0}}
\expandafter\def\csname rsv@m-r1q7_w3-wiki-ci\endcsname{\ensuremath{[+14.2, +32.4\%]}}
\expandafter\def\csname rsv@m-r1q7_w3-wiki-dacc\endcsname{$-$4.8}
\expandafter\def\csname rsv@m-r1q7_w3-wiki-dloss\endcsname{\ensuremath{4.8}}
\expandafter\def\csname rsv@m-r1q7_w3-wiki-len\endcsname{\ensuremath{+23.3\%}}
\expandafter\def\csname rsv@math_greedy-bf-acc\endcsname{\ensuremath{97.8}}
\expandafter\def\csname rsv@math_greedy-bf-tok\endcsname{\ensuremath{4.5}k}
\expandafter\def\csname rsv@math_greedy-gap-ci\endcsname{\ensuremath{[+78.9, +108.7\%]}}
\expandafter\def\csname rsv@math_greedy-gap-dacc\endcsname{$-$19.6}
\expandafter\def\csname rsv@math_greedy-gap-len\endcsname{\ensuremath{+93.5\%}}
\expandafter\def\csname rsv@math_greedy-n\endcsname{\ensuremath{378}}
\expandafter\def\csname rsv@math_greedy-self-acc\endcsname{\ensuremath{96.0}}
\expandafter\def\csname rsv@math_greedy-self-ci\endcsname{[$-$16.5, $-$6.5\%]}
\expandafter\def\csname rsv@math_greedy-self-dacc\endcsname{$-$1.8}
\expandafter\def\csname rsv@math_greedy-self-dloss\endcsname{\ensuremath{1.8}}
\expandafter\def\csname rsv@math_greedy-self-len\endcsname{$-$11.8\%}
\expandafter\def\csname rsv@math_greedy-wiki-acc\endcsname{\ensuremath{76.4}}
\expandafter\def\csname rsv@math_greedy-wiki-ci\endcsname{\ensuremath{[+59.7, +82.1\%]}}
\expandafter\def\csname rsv@math_greedy-wiki-dacc\endcsname{$-$21.4}
\expandafter\def\csname rsv@math_greedy-wiki-dloss\endcsname{\ensuremath{21.4}}
\expandafter\def\csname rsv@math_greedy-wiki-len\endcsname{\ensuremath{+70.6\%}}
\expandafter\def\csname rsv@math_samp-bf-acc\endcsname{\ensuremath{97.8}}
\expandafter\def\csname rsv@math_samp-bf-tok\endcsname{\ensuremath{4.0}k}
\expandafter\def\csname rsv@math_samp-gap-ci\endcsname{\ensuremath{[+55.9, +96.0\%]}}
\expandafter\def\csname rsv@math_samp-gap-dacc\endcsname{$-$16.7}
\expandafter\def\csname rsv@math_samp-gap-len\endcsname{\ensuremath{+73.9\%}}
\expandafter\def\csname rsv@math_samp-n\endcsname{\ensuremath{313}}
\expandafter\def\csname rsv@math_samp-self-acc\endcsname{\ensuremath{96.3}}
\expandafter\def\csname rsv@math_samp-self-ci\endcsname{[$-$11.5, +5.9\%]}
\expandafter\def\csname rsv@math_samp-self-dacc\endcsname{$-$1.5}
\expandafter\def\csname rsv@math_samp-self-dloss\endcsname{\ensuremath{1.5}}
\expandafter\def\csname rsv@math_samp-self-len\endcsname{$-$2.9\%}
\expandafter\def\csname rsv@math_samp-wiki-acc\endcsname{\ensuremath{79.6}}
\expandafter\def\csname rsv@math_samp-wiki-ci\endcsname{\ensuremath{[+54.0, +85.3\%]}}
\expandafter\def\csname rsv@math_samp-wiki-dacc\endcsname{$-$18.2}
\expandafter\def\csname rsv@math_samp-wiki-dloss\endcsname{\ensuremath{18.2}}
\expandafter\def\csname rsv@math_samp-wiki-len\endcsname{\ensuremath{+68.9\%}}
\expandafter\def\csname rsv@pi-human\endcsname{\ensuremath{0.47}}
\expandafter\def\csname rsv@pi-human-ci\endcsname{\ensuremath{[0.42, 0.52]}}
\expandafter\def\csname rsv@pi-n\endcsname{\ensuremath{288}}
\expandafter\def\csname rsv@pi-r1trace\endcsname{\ensuremath{0.14}}
\expandafter\def\csname rsv@pi-r1trace-ci\endcsname{\ensuremath{[0.09, 0.20]}}
\expandafter\def\csname rsv@pi-selfchat\endcsname{\ensuremath{1.29}}
\expandafter\def\csname rsv@pi-selfchat-ci\endcsname{\ensuremath{[1.21, 1.38]}}
\expandafter\def\csname rsv@pi-wikithink\endcsname{\ensuremath{1.01}}
\expandafter\def\csname rsv@pi-wikithink-ci\endcsname{\ensuremath{[0.94, 1.08]}}
\expandafter\def\csname rsv@posL-human\endcsname{\ensuremath{+27.8\%}}
\expandafter\def\csname rsv@posL-r1trace\endcsname{\ensuremath{+5.4\%}}
\expandafter\def\csname rsv@posL-self\endcsname{$-$3.1\%}
\expandafter\def\csname rsv@posL-selfchat\endcsname{\ensuremath{+107.9\%}}
\expandafter\def\csname rsv@posL-wiki\endcsname{\ensuremath{+75.0\%}}
\expandafter\def\csname rsv@posL-wikithink\endcsname{\ensuremath{+75.7\%}}
\expandafter\def\csname rsv@prior-gpqa-ci\endcsname{\ensuremath{[+3.0, +18.1\%]}}
\expandafter\def\csname rsv@prior-gpqa-ctir\endcsname{\ensuremath{+10.3\%}}
\expandafter\def\csname rsv@prior-gsm8k-ci\endcsname{\ensuremath{[+38.1, +47.2\%]}}
\expandafter\def\csname rsv@prior-gsm8k-ctir\endcsname{\ensuremath{+42.6\%}}
\expandafter\def\csname rsv@r7-arms\endcsname{\ensuremath{4}}
\expandafter\def\csname rsv@r7-cself\endcsname{$-$0.90}
\expandafter\def\csname rsv@r7-cwiki\endcsname{\ensuremath{+0.70}}
\expandafter\def\csname rsv@r7-hs-tok\endcsname{\ensuremath{272{,}852}}
\expandafter\def\csname rsv@r7-hs-traces\endcsname{\ensuremath{26}}
\expandafter\def\csname rsv@r7-mix25\endcsname{\ensuremath{0.07}}
\expandafter\def\csname rsv@r7-mix50\endcsname{\ensuremath{0.15}}
\expandafter\def\csname rsv@r7-mix75\endcsname{\ensuremath{0.28}}
\expandafter\def\csname rsv@r7-n\endcsname{\ensuremath{288}}
\expandafter\def\csname rsv@r7-nmain\endcsname{\ensuremath{14}}
\expandafter\def\csname rsv@r7-p\endcsname{\ensuremath{0.167}}
\expandafter\def\csname rsv@r7-pairs-agree\endcsname{\ensuremath{5}}
\expandafter\def\csname rsv@r7-pairs-n\endcsname{\ensuremath{6}}
\expandafter\def\csname rsv@r7-rL\endcsname{\ensuremath{+0.67}}
\expandafter\def\csname rsv@r7-rho\endcsname{\ensuremath{+0.80}}
\expandafter\def\csname rsv@r7-rkl\endcsname{\ensuremath{+0.92}}
\expandafter\def\csname rsv@r7-within\endcsname{\ensuremath{1}}
\expandafter\def\csname rsv@rC-d0\endcsname{\ensuremath{+24.1\%}}
\expandafter\def\csname rsv@rC-d0-ci\endcsname{\ensuremath{[+16.6, +31.8\%]}}
\expandafter\def\csname rsv@rC-d1\endcsname{\ensuremath{+7.4\%}}
\expandafter\def\csname rsv@rC-d1-ci\endcsname{[$-$0.7, +16.0\%]}
\expandafter\def\csname rsv@riskph-V\endcsname{\ensuremath{39}}
\expandafter\def\csname rsv@riskph-dacc\endcsname{\ensuremath{5.4}}
\expandafter\def\csname rsv@riskph-len\endcsname{\ensuremath{+28.9\%}}
\expandafter\def\csname rsv@riskph-n\endcsname{\ensuremath{500}}
\expandafter\def\csname rsv@riskph-oth-fail\endcsname{\ensuremath{4}}
\expandafter\def\csname rsv@riskph-oth-maxdacc\endcsname{\ensuremath{19}}
\expandafter\def\csname rsv@riskph-oth-maxlen\endcsname{\ensuremath{+86\%}}
\expandafter\def\csname rsv@riskph-oth-mindacc\endcsname{\ensuremath{17}}
\expandafter\def\csname rsv@riskph-oth-minlen\endcsname{\ensuremath{+56\%}}
\expandafter\def\csname rsv@riskph-oth-n\endcsname{\ensuremath{4}}
\expandafter\def\csname rsv@riskph-p10\endcsname{\ensuremath{0.055}}
\expandafter\def\csname rsv@riskph-pass\endcsname{\ensuremath{4}}
\expandafter\def\csname rsv@riskph-risk\endcsname{\ensuremath{7.8\%}}
\expandafter\def\csname rsv@riskph-rows\endcsname{\ensuremath{5}}
\expandafter\def\csname rsv@scatter-cross\endcsname{\ensuremath{0}}
\expandafter\def\csname rsv@scatter-n\endcsname{\ensuremath{24}}
\expandafter\def\csname rsv@scatter-pairs\endcsname{\ensuremath{43}}
\expandafter\def\csname rsv@scatter-top-ci\endcsname{\ensuremath{[17.8, 28.0\%]}}
\expandafter\def\csname rsv@scatter-top-dacc\endcsname{\ensuremath{0.2}}
\expandafter\def\csname rsv@scatter-top-len\endcsname{\ensuremath{22.9\%}}
\expandafter\def\csname rsv@serve-greedy-BF16-b1\endcsname{\ensuremath{1.00}}
\expandafter\def\csname rsv@serve-greedy-BF16-b256\endcsname{\ensuremath{1.00}}
\expandafter\def\csname rsv@serve-greedy-W3-self-b1\endcsname{\ensuremath{0.33}}
\expandafter\def\csname rsv@serve-greedy-W3-self-b256\endcsname{\ensuremath{0.89}}
\expandafter\def\csname rsv@serve-greedy-W3-wiki-b1\endcsname{\ensuremath{0.89}}
\expandafter\def\csname rsv@serve-greedy-W3-wiki-b256\endcsname{\ensuremath{3.23}}
\expandafter\def\csname rsv@serve-samp-AWQ-W3-self-b1\endcsname{\ensuremath{0.39}}
\expandafter\def\csname rsv@serve-samp-AWQ-W3-self-b256\endcsname{\ensuremath{1.12}}
\expandafter\def\csname rsv@serve-samp-AWQ-W3-wiki-b1\endcsname{\ensuremath{0.40}}
\expandafter\def\csname rsv@serve-samp-AWQ-W3-wiki-b256\endcsname{\ensuremath{1.17}}
\expandafter\def\csname rsv@serve-samp-BF16-b1\endcsname{\ensuremath{1.00}}
\expandafter\def\csname rsv@serve-samp-BF16-b256\endcsname{\ensuremath{1.00}}
\expandafter\def\csname rsv@serve-samp-W3-self-b1\endcsname{\ensuremath{0.33}}
\expandafter\def\csname rsv@serve-samp-W3-self-b256\endcsname{\ensuremath{0.91}}
\expandafter\def\csname rsv@serve-samp-W3-wiki-b1\endcsname{\ensuremath{0.76}}
\expandafter\def\csname rsv@serve-samp-W3-wiki-b256\endcsname{\ensuremath{2.50}}
\expandafter\def\csname rsv@serve-samp-W4-self-b1\endcsname{\ensuremath{0.45}}
\expandafter\def\csname rsv@serve-samp-W4-self-b256\endcsname{\ensuremath{1.14}}
\expandafter\def\csname rsv@serve-samp-W4-wiki-b1\endcsname{\ensuremath{0.50}}
\expandafter\def\csname rsv@serve-samp-W4-wiki-b256\endcsname{\ensuremath{1.37}}
\expandafter\def\csname rsv@t-Cgpqa-ci\endcsname{\ensuremath{[+9.3, +27.4\%]}}
\expandafter\def\csname rsv@t-Cgpqa-n\endcsname{\ensuremath{93}}
\expandafter\def\csname rsv@t-Cgpqa-p\endcsname{\ensuremath{0.0002}}
\expandafter\def\csname rsv@t-Cgpqa-pct\endcsname{\ensuremath{+18.0\%}}
\expandafter\def\csname rsv@t-Cgsm8k-ci\endcsname{\ensuremath{[+33.3, +44.8\%]}}
\expandafter\def\csname rsv@t-Cgsm8k-n\endcsname{\ensuremath{1180}}
\expandafter\def\csname rsv@t-Cgsm8k-p\endcsname{\ensuremath{0.0002}}
\expandafter\def\csname rsv@t-Cgsm8k-pct\endcsname{\ensuremath{+39.1\%}}
\expandafter\def\csname rsv@t-Dgpqa-ci\endcsname{[$-$0.0, +10.9\%]}
\expandafter\def\csname rsv@t-Dgpqa-n\endcsname{\ensuremath{74}}
\expandafter\def\csname rsv@t-Dgpqa-p\endcsname{\ensuremath{0.051}}
\expandafter\def\csname rsv@t-Dgpqa-pct\endcsname{\ensuremath{+5.3\%}}
\expandafter\def\csname rsv@t-Dgsm8k-ci\endcsname{[$-$5.9, +1.7\%]}
\expandafter\def\csname rsv@t-Dgsm8k-n\endcsname{\ensuremath{1196}}
\expandafter\def\csname rsv@t-Dgsm8k-p\endcsname{\ensuremath{0.314}}
\expandafter\def\csname rsv@t-Dgsm8k-pct\endcsname{$-$2.0\%}
\expandafter\def\csname rsv@t-EA-ci\endcsname{\ensuremath{[+2.3, +7.8\%]}}
\expandafter\def\csname rsv@t-EA-delta\endcsname{\ensuremath{13.6\%}}
\expandafter\def\csname rsv@t-EA-n\endcsname{\ensuremath{451}}
\expandafter\def\csname rsv@t-EA-p\endcsname{\ensuremath{0.0004}}
\expandafter\def\csname rsv@t-EA-pct\endcsname{\ensuremath{+5.0\%}}
\expandafter\def\csname rsv@t-EF-ci\endcsname{[$-$2.4, +5.1\%]}
\expandafter\def\csname rsv@t-EF-delta\endcsname{\ensuremath{13.6\%}}
\expandafter\def\csname rsv@t-EF-n\endcsname{\ensuremath{304}}
\expandafter\def\csname rsv@t-EF-p\endcsname{\ensuremath{0.491}}
\expandafter\def\csname rsv@t-EF-pct\endcsname{\ensuremath{+1.3\%}}
\expandafter\def\csname rsv@t-EK-ci\endcsname{[$-$29.3, $-$22.1\%]}
\expandafter\def\csname rsv@t-EK-delta\endcsname{\ensuremath{13.6\%}}
\expandafter\def\csname rsv@t-EK-n\endcsname{\ensuremath{313}}
\expandafter\def\csname rsv@t-EK-p\endcsname{\ensuremath{0.0002}}
\expandafter\def\csname rsv@t-EK-pct\endcsname{$-$25.8\%}
\expandafter\def\csname rsv@t-ES-ci\endcsname{\ensuremath{[+95.1, +121.2\%]}}
\expandafter\def\csname rsv@t-ES-delta\endcsname{\ensuremath{13.6\%}}
\expandafter\def\csname rsv@t-ES-n\endcsname{\ensuremath{373}}
\expandafter\def\csname rsv@t-ES-p\endcsname{\ensuremath{0.0002}}
\expandafter\def\csname rsv@t-ES-pct\endcsname{\ensuremath{+107.6\%}}
\expandafter\def\csname rsv@t-EW4-ci\endcsname{\ensuremath{[+1.1, +8.8\%]}}
\expandafter\def\csname rsv@t-EW4-delta\endcsname{\ensuremath{24.1\%}}
\expandafter\def\csname rsv@t-EW4-n\endcsname{\ensuremath{471}}
\expandafter\def\csname rsv@t-EW4-p\endcsname{\ensuremath{0.013}}
\expandafter\def\csname rsv@t-EW4-pct\endcsname{\ensuremath{+4.9\%}}
\expandafter\def\csname rsv@t-GD-ci\endcsname{[$-$5.1, +2.6\%]}
\expandafter\def\csname rsv@t-GD-ciN\endcsname{[$-$4.6, +2.0\%]}
\expandafter\def\csname rsv@t-GD-draws\endcsname{$-$0.4\%, $-$2.4\%, $-$3.3\%}
\expandafter\def\csname rsv@t-GD-n\endcsname{\ensuremath{453}}
\expandafter\def\csname rsv@t-GD-p\endcsname{\ensuremath{0.513}}
\expandafter\def\csname rsv@t-GD-pct\endcsname{$-$1.3\%}
\expandafter\def\csname rsv@t-GI-ci\endcsname{[$-$5.8, +1.2\%]}
\expandafter\def\csname rsv@t-GI-ciN\endcsname{[$-$5.2, +0.7\%]}
\expandafter\def\csname rsv@t-GI-draws\endcsname{+0.5\%, $-$2.2\%, $-$1.1\%}
\expandafter\def\csname rsv@t-GI-n\endcsname{\ensuremath{284}}
\expandafter\def\csname rsv@t-GI-p\endcsname{\ensuremath{0.202}}
\expandafter\def\csname rsv@t-GI-pct\endcsname{$-$2.3\%}
\expandafter\def\csname rsv@t-QC-ci\endcsname{[$-$6.2, +3.4\%]}
\expandafter\def\csname rsv@t-QC-delta\endcsname{\ensuremath{24.1\%}}
\expandafter\def\csname rsv@t-QC-n\endcsname{\ensuremath{438}}
\expandafter\def\csname rsv@t-QC-p\endcsname{\ensuremath{0.529}}
\expandafter\def\csname rsv@t-QC-pct\endcsname{$-$1.6\%}
\expandafter\def\csname rsv@t-QdC-ci\endcsname{[$-$50.8, $-$41.3\%]}
\expandafter\def\csname rsv@t-QdC-delta\endcsname{\ensuremath{26.6\%}}
\expandafter\def\csname rsv@t-QdC-n\endcsname{\ensuremath{309}}
\expandafter\def\csname rsv@t-QdC-p\endcsname{\ensuremath{0.0002}}
\expandafter\def\csname rsv@t-QdC-pct\endcsname{$-$46.2\%}
\expandafter\def\csname rsv@t-RC-ci\endcsname{\ensuremath{[+8.3, +19.4\%]}}
\expandafter\def\csname rsv@t-RC-delta\endcsname{\ensuremath{16.5\%}}
\expandafter\def\csname rsv@t-RC-n\endcsname{\ensuremath{394}}
\expandafter\def\csname rsv@t-RC-p\endcsname{\ensuremath{0.0002}}
\expandafter\def\csname rsv@t-RC-pct\endcsname{\ensuremath{+13.8\%}}
\expandafter\def\csname rsv@v9-ctirI-ci\endcsname{[+2.6, +15.7]}
\expandafter\def\csname rsv@v9-ctirI-p\endcsname{0.008}
\expandafter\def\csname rsv@v9-ctirI-pc\endcsname{+8.9\%}
\expandafter\def\csname rsv@v9-dgpqa-ci\endcsname{[$-$0.0, +10.9]}
\expandafter\def\csname rsv@v9-dgpqa-p\endcsname{0.051}
\expandafter\def\csname rsv@v9-dgpqa-pc\endcsname{+5.3\%}
\expandafter\def\csname rsv@v9-h0-ci\endcsname{[$-$10.2, +21.4]}
\expandafter\def\csname rsv@v9-h0-pc\endcsname{+4.1\%}
\expandafter\def\csname rsv@v9-h1-q4b-ci\endcsname{[$-$1.9, +90.3]}
\expandafter\def\csname rsv@v9-h1-q4b-n\endcsname{11}
\expandafter\def\csname rsv@v9-h1-q4b-pc\endcsname{+38.9\%}
\expandafter\def\csname rsv@v9-h1-r1q7-ci\endcsname{[+2.6, +46.7]}
\expandafter\def\csname rsv@v9-h1-r1q7-n\endcsname{21}
\expandafter\def\csname rsv@v9-h1-r1q7-pc\endcsname{+23.6\%}
\expandafter\def\csname rsv@v9-h2-q4b-ci\endcsname{[+8.9, +27.1]}
\expandafter\def\csname rsv@v9-h2-q4b-n\endcsname{38}
\expandafter\def\csname rsv@v9-h2-q4b-pc\endcsname{+18.0\%}
\expandafter\def\csname rsv@v9-h2-r1q7-ci\endcsname{[$-$25.8, +43.1]}
\expandafter\def\csname rsv@v9-h2-r1q7-n\endcsname{16}
\expandafter\def\csname rsv@v9-h2-r1q7-pc\endcsname{+5.0\%}
\expandafter\def\csname rsv@v9-main-C-ci\endcsname{[+84.5, +116.5]}
\expandafter\def\csname rsv@v9-main-C-p\endcsname{$<$0.001}
\expandafter\def\csname rsv@v9-main-C-pc\endcsname{+99.7\%}
\expandafter\def\csname rsv@v9-main-C-pq\endcsname{<0.001}
\expandafter\def\csname rsv@v9-main-D-ci\endcsname{[$-$7.9, +3.2]}
\expandafter\def\csname rsv@v9-main-D-p\endcsname{0.365}
\expandafter\def\csname rsv@v9-main-D-pc\endcsname{$-$2.6\%}
\expandafter\def\csname rsv@v9-main-D-pq\endcsname{=0.365}
\expandafter\def\csname rsv@v9-main-I-ci\endcsname{[$-$4.6, +5.9]}
\expandafter\def\csname rsv@v9-main-I-p\endcsname{0.845}
\expandafter\def\csname rsv@v9-main-I-pc\endcsname{+0.5\%}
\expandafter\def\csname rsv@v9-main-I-pq\endcsname{=0.845}
\expandafter\def\csname rsv@v9-mech-w4self-seg\endcsname{+14.4\%}
\expandafter\def\csname rsv@v9-s2seg-q4b-mix25\endcsname{+17.2\%}
\expandafter\def\csname rsv@v9-s2seg-q4b-mix50\endcsname{+11.5\%}
\expandafter\def\csname rsv@v9-s2seg-q4b-mix75\endcsname{$-$8.3\%}
\expandafter\def\csname rsv@v9-s2seg-q4b-rtn\endcsname{+240.9\%}
\expandafter\def\csname rsv@v9-s2seg-r1q7-wiki\endcsname{+64.6\%}
\expandafter\def\csname rsv@v9-split-q3r1-05-exc\endcsname{--}
\expandafter\def\csname rsv@v9-split-q3r1-05-mean\endcsname{--}
\expandafter\def\csname rsv@v9-split-q3r1-05-sel\endcsname{0}
\expandafter\def\csname rsv@v9-split-q3r1-10-exc\endcsname{100.0\%}
\expandafter\def\csname rsv@v9-split-q3r1-10-mean\endcsname{15.8\%}
\expandafter\def\csname rsv@v9-split-q3r1-10-sel\endcsname{2}
\expandafter\def\csname rsv@v9-split-q4b-05-exc\endcsname{0.0\%}
\expandafter\def\csname rsv@v9-split-q4b-05-mean\endcsname{2.7\%}
\expandafter\def\csname rsv@v9-split-q4b-05-sel\endcsname{867}
\expandafter\def\csname rsv@v9-split-q4b-10-exc\endcsname{0.0\%}
\expandafter\def\csname rsv@v9-split-q4b-10-mean\endcsname{2.6\%}
\expandafter\def\csname rsv@v9-split-q4b-10-sel\endcsname{1{,}000}
\expandafter\def\csname rsv@v9-split-q4h-05-exc\endcsname{0.0\%}
\expandafter\def\csname rsv@v9-split-q4h-05-mean\endcsname{2.9\%}
\expandafter\def\csname rsv@v9-split-q4h-05-sel\endcsname{648}
\expandafter\def\csname rsv@v9-split-q4h-10-exc\endcsname{0.0\%}
\expandafter\def\csname rsv@v9-split-q4h-10-mean\endcsname{2.5\%}
\expandafter\def\csname rsv@v9-split-q4h-10-sel\endcsname{1{,}000}
\expandafter\def\csname rsv@v9-split-r1q1-05-exc\endcsname{--}
\expandafter\def\csname rsv@v9-split-r1q1-05-mean\endcsname{--}
\expandafter\def\csname rsv@v9-split-r1q1-05-sel\endcsname{0}
\expandafter\def\csname rsv@v9-split-r1q1-10-exc\endcsname{--}
\expandafter\def\csname rsv@v9-split-r1q1-10-mean\endcsname{--}
\expandafter\def\csname rsv@v9-split-r1q1-10-sel\endcsname{0}
\expandafter\def\csname rsv@v9-split-r1q7-05-exc\endcsname{12.4\%}
\expandafter\def\csname rsv@v9-split-r1q7-05-mean\endcsname{3.0\%}
\expandafter\def\csname rsv@v9-split-r1q7-05-sel\endcsname{741}
\expandafter\def\csname rsv@v9-split-r1q7-10-exc\endcsname{0.0\%}
\expandafter\def\csname rsv@v9-split-r1q7-10-mean\endcsname{4.0\%}
\expandafter\def\csname rsv@v9-split-r1q7-10-sel\endcsname{1{,}000}
\expandafter\def\csname rsv@v9-t1-ci\endcsname{[+16.6, +31.8]}
\expandafter\def\csname rsv@v9-t1-pc\endcsname{+24.1\%}
\expandafter\def\csname rsv@v9-t2-ci\endcsname{[+51.5, +72.3]}
\expandafter\def\csname rsv@v9-t2-pc\endcsname{+61.5\%}
\expandafter\def\csname rsv@v9-t3-ci\endcsname{[+44.5, +86.2]}
\expandafter\def\csname rsv@v9-t3-pc\endcsname{+64.6\%}
\expandafter\def\csname rsv@v9-lvl-self-1\endcsname{$-$22.9\%}
\expandafter\def\csname rsv@v9-lvl-self-1-dacc\endcsname{+0.0}
\expandafter\def\csname rsv@v9-lvl-self-2\endcsname{$-$18.5\%}
\expandafter\def\csname rsv@v9-lvl-self-2-dacc\endcsname{+0.0}
\expandafter\def\csname rsv@v9-lvl-self-3\endcsname{$-$1.3\%}
\expandafter\def\csname rsv@v9-lvl-self-3-dacc\endcsname{+1.0}
\expandafter\def\csname rsv@v9-lvl-self-4\endcsname{$-$8.6\%}
\expandafter\def\csname rsv@v9-lvl-self-4-dacc\endcsname{+0.0}
\expandafter\def\csname rsv@v9-lvl-self-5\endcsname{$-$7.0\%}
\expandafter\def\csname rsv@v9-lvl-self-5-dacc\endcsname{$-$6.0}
\expandafter\def\csname rsv@cs4-human-d0-items\endcsname{\ensuremath{2{,}100}}
\expandafter\def\csname rsv@cs4-human-d0-tok\endcsname{\ensuremath{1{,}000{,}265}}
\expandafter\def\csname rsv@cs4-human-d1-items\endcsname{\ensuremath{2{,}100}}
\expandafter\def\csname rsv@cs4-human-d1-tok\endcsname{\ensuremath{1{,}000{,}265}}
\expandafter\def\csname rsv@cs4-r1trace-d0-items\endcsname{\ensuremath{256}}
\expandafter\def\csname rsv@cs4-r1trace-d0-tok\endcsname{\ensuremath{1{,}588{,}159}}
\expandafter\def\csname rsv@cs4-r1trace-d1-items\endcsname{\ensuremath{256}}
\expandafter\def\csname rsv@cs4-r1trace-d1-tok\endcsname{\ensuremath{1{,}588{,}159}}
\expandafter\def\csname rsv@cs4-selfchat-d0-items\endcsname{\ensuremath{391}}
\expandafter\def\csname rsv@cs4-selfchat-d0-tok\endcsname{\ensuremath{1{,}000{,}339}}
\expandafter\def\csname rsv@cs4-selfchat-d1-items\endcsname{\ensuremath{397}}
\expandafter\def\csname rsv@cs4-selfchat-d1-tok\endcsname{\ensuremath{1{,}000{,}079}}
\expandafter\def\csname rsv@cs4-wikithink-d0-items\endcsname{\ensuremath{256}}
\expandafter\def\csname rsv@cs4-wikithink-d0-tok\endcsname{\ensuremath{2{,}568{,}564}}
\expandafter\def\csname rsv@cs4-wikithink-d1-items\endcsname{\ensuremath{256}}
\expandafter\def\csname rsv@cs4-wikithink-d1-tok\endcsname{\ensuremath{2{,}568{,}564}}
\expandafter\def\csname rsv@dec-aime25-ci\endcsname{\ensuremath{[+4.5, +24.5\%]}}
\expandafter\def\csname rsv@dec-aime25-pct\endcsname{\ensuremath{+14.4\%}}
\expandafter\def\csname rsv@dec-aimeL-ci\endcsname{\ensuremath{[+8.9, +27.1\%]}}
\expandafter\def\csname rsv@dec-aimeL-pct\endcsname{\ensuremath{+18.0\%}}
\expandafter\def\csname rsv@dec-aimeall-ci\endcsname{\ensuremath{[+4.0, +18.3\%]}}
\expandafter\def\csname rsv@dec-aimeall-pct\endcsname{\ensuremath{+11.0\%}}
\expandafter\def\csname rsv@dec-hard-ci\endcsname{[$-$7.4, +5.3\%]}
\expandafter\def\csname rsv@dec-hard-pct\endcsname{$-$1.4\%}
\expandafter\def\csname rsv@mg-11-dec\endcsname{\ensuremath{19.4\%}}
\expandafter\def\csname rsv@mg-11-inc\endcsname{\ensuremath{24.1\%}}
\expandafter\def\csname rsv@mg-22-dec\endcsname{\ensuremath{14.1\%}}
\expandafter\def\csname rsv@mg-22-inc\endcsname{\ensuremath{16.5\%}}
\expandafter\def\csname rsv@mg-25-dec\endcsname{\ensuremath{12.0\%}}
\expandafter\def\csname rsv@mg-25-inc\endcsname{\ensuremath{13.6\%}}
\expandafter\def\csname rsv@mg-awq-dec\endcsname{\ensuremath{21.0\%}}
\expandafter\def\csname rsv@mg-awq-inc\endcsname{\ensuremath{26.6\%}}
\expandafter\def\csname rsv@mg-sigma\endcsname{\ensuremath{0.078}}
\expandafter\def\csname rsv@ph-hr-d0\endcsname{\ensuremath{+24.3\%}}
\expandafter\def\csname rsv@ph-hr-d1\endcsname{\ensuremath{+5.0\%}}
\expandafter\def\csname rsv@ph-hr-n\endcsname{\ensuremath{456}}
\expandafter\def\csname rsv@ph-hr-pct\endcsname{\ensuremath{+15.0\%}}
\expandafter\def\csname rsv@ph-hs-n\endcsname{\ensuremath{450}}
\expandafter\def\csname rsv@ph-hs-pct\endcsname{\ensuremath{+20.6\%}}
\expandafter\def\csname rsv@pi-n-x\endcsname{\ensuremath{288}}
\expandafter\def\csname rsv@r1q7-greedy-rep\endcsname{\ensuremath{+6.1\%}}
\expandafter\def\csname rsv@r1q7-greedy-self\endcsname{\ensuremath{+8.0\%}}
\expandafter\def\csname rsv@risk-human-V\endcsname{\ensuremath{15}}
\expandafter\def\csname rsv@risk-human-len\endcsname{\ensuremath{+27.2\%}}
\expandafter\def\csname rsv@risk-human-n\endcsname{\ensuremath{500}}
\expandafter\def\csname rsv@risk-human-risk\endcsname{\ensuremath{3.0\%}}
\expandafter\def\csname rsv@x22-C-ci\endcsname{[$-$41.0, $-$26.1\%]}
\expandafter\def\csname rsv@x22-C-cip\endcsname{[$-$36.8, $-$30.6\%]}
\expandafter\def\csname rsv@x22-C-pct\endcsname{$-$33.8\%}
\expandafter\def\csname rsv@x22-F-ci\endcsname{[$-$18.1, +1.2\%]}
\expandafter\def\csname rsv@x22-F-cip\endcsname{[$-$12.0, $-$6.0\%]}
\expandafter\def\csname rsv@x22-F-pct\endcsname{$-$9.0\%}
\expandafter\def\csname rsv@x22-I-ci\endcsname{[$-$33.3, +1.4\%]}
\expandafter\def\csname rsv@x22-I-cip\endcsname{[$-$21.8, $-$13.7\%]}
\expandafter\def\csname rsv@x22-I-pct\endcsname{$-$17.8\%}
\expandafter\def\csname rsv@x22-n\endcsname{\ensuremath{288}}
\expandafter\def\csname rsv@main6-n\endcsname{\ensuremath{347}}
\expandafter\def\csname rsv@mg-band\endcsname{\ensuremath{11.4\%}}
\expandafter\def\csname rsv@sd-ratio\endcsname{\ensuremath{3.6}}
\expandafter\def\csname rsv@seg-infl-n\endcsname{\ensuremath{32}}
\expandafter\def\csname rsv@seg-pe-word\endcsname{two}
\expandafter\def\csname rsv@seg-wiki-short\endcsname{\ensuremath{22\%}}
\expandafter\def\csname rsv@seg-wiki-x\endcsname{\ensuremath{2.2}}
\expandafter\def\csname rsv@v20-acc-n\endcsname{36}
\expandafter\def\csname rsv@v20-acc-rho\endcsname{$-$0.73}
\expandafter\def\csname rsv@v20-risk-n\endcsname{15}
\expandafter\def\csname rsv@v20-risk-pass\endcsname{11}
\expandafter\def\csname rsv@v20-risk-pass-max\endcsname{39}
\expandafter\def\csname rsv@v20-risk-fail\endcsname{4}
\expandafter\def\csname rsv@v20-risk-fail-min\endcsname{85}
\expandafter\def\csname rsv@v20-risk-lmin\endcsname{$-$8.2\%}
\expandafter\def\csname rsv@v20-risk-lmax\endcsname{+28.9\%}
\expandafter\def\csname rsv@v20-risk05-pass\endcsname{8}
\expandafter\def\csname rsv@v20-risk05-lmin\endcsname{$-$8.2\%}
\expandafter\def\csname rsv@v20-risk05-lmax\endcsname{+7.9\%}
\expandafter\def\csname rsv@v20-risk-big\endcsname{4}
\expandafter\def\csname rsv@v20-risk-big-fail\endcsname{3}
\expandafter\def\csname rsv@v20-ref0-len\endcsname{+27.2\%}
\expandafter\def\csname rsv@v20-ref0-loss\endcsname{3.0\%}
\newcommand{\rstbd}{\textcolor{orange!80!black}{TBD}}
\newcommand{\rsv}[1]{\ifcsname rsv@#1\endcsname\csname rsv@#1\endcsname\else\rstbd\fi}

\newcommand{\shincitet}{\citet{shin2026qwer}}\newcommand{\pilot}{our earlier report~\citep{shin2026qwer}}

\newcommand{\Lm}{L}
\newcommand{\Pstar}{P^{*}}
\newcommand{\qwen}{Qwen3-4B-Thinking}
\newcommand{\qwenh}{Qwen3-4B-H}
\newcommand{\rone}{R1-Qwen-7B}
\newcommand{\ronesmall}{R1-Qwen-1.5B}
\newcommand{\roneeight}{R1-Qwen3-8B}
\newcommand{\rllama}{R1-Llama-8B}
\renewcommand{\paragraph}[1]{\subsubsection*{#1}}
\newif\ifcenterheads \centerheadsfalse %
\titleformat{\section}{\normalfont\Large\bfseries\centering}{\thesection}{0.8em}{}

\title{Calibration Shapes Reasoning Length:\\ Data Source and Random Draws in Three-Bit GPTQ}

\author{Minseok Shin}
\affiliation{Horcrux Technologies, Seoul, Republic of Korea}
\contact{https://www.horcruxtechnologies.com\\minseokshin@horcruxtechnologies.com\quad stevenshin16@korea.ac.kr}

\newcommand{\abstracttext}{%
Reports on three-bit GPTQ versions of Qwen3-4B disagree on whether quantization lengthens reasoning, and differ in calibration data and decoding. We cross both in a preregistered study of Qwen3-4B-Thinking-2507, calibrated on its own reasoning traces or on WikiText. On MATH-500 problems that full precision also solves, WikiText lengthens reasoning: \rsv{v9-main-C-pc} over self traces in the registered test on one calibration draw, \drawCmeanPct{} averaged over five random draws. Accuracy is \rsv{math_samp-wiki-acc}\%, against \rsv{math_samp-self-acc}\%. The effect recurs on GSM8K and the hybrid Qwen3-4B (one draw each); on GPQA-Diamond and DeepSeek-R1-Distill-Qwen-7B it stays within the draw spread, and with AWQ it is not detected. Self traces do not always prevent this (GSM8K: \rsv{gsm8k_samp-self-len} over full precision). With self traces, no decoding effect is detected on these three benchmarks, but greedy decoding lengthens reasoning on AIME in one exploratory draw. Registered tests on MATH-500 support the role of content: plain math text gives shorter reasoning than WikiText there, though not on GSM8K. The self-trace draw alone moves MATH-500 length by about 20 points, so one quantized model says little about 10\% effects.}

\begin{document}
\qwerfront{\abstracttext}

\section{Introduction}
\label{sec:intro}

Reasoning models write thousands of tokens per answer~\citep{deepseek2025r1,yang2025qwen3}. Weight-only quantization cuts the memory traffic
per decoding step, mostly at small batch sizes~\citep{frantar2023gptq,frantar2025marlin}, but longer
reasoning gives part of this saving back. For three-bit GPTQ versions of
Qwen3-4B, reports range from no detectable change in length to more than double, differing in calibration data and decoding at once (\S\ref{sec:related}).

\begin{figure*}[t]
\centering\hyphenpenalty=10000\exhyphenpenalty=10000
\definecolor{ovSelf}{HTML}{00B894}
\definecolor{ovWiki}{HTML}{6A4CE2}
\definecolor{ovInk}{HTML}{4D4D4D}
\definecolor{ovLine}{HTML}{9A9A9A}
\definecolor{ovBand}{HTML}{EEF1F5}
\colorlet{ovSelfText}{ovSelf!65!black}
\begin{tikzpicture}[
  font=\scriptsize, >={Stealth[length=4pt,width=3.5pt]},
  box/.style={draw=ovLine, fill=white, rounded corners=2pt, line width=0.5pt, align=center, inner sep=3pt,
              minimum height=0.78cm},
  selfbox/.style={box, draw=ovSelf, fill=ovSelf!9, line width=0.8pt},
  wikibox/.style={box, draw=ovWiki, fill=ovWiki!9, line width=0.8pt},
  arr/.style={->, draw=ovInk, line width=0.6pt},
  band/.style={fill=ovBand, draw=none, rounded corners=4pt, inner xsep=2pt, inner ysep=2pt},
  bandlabel/.style={anchor=north, font=\scriptsize\bfseries, text=ovInk, inner sep=1pt}]
\node[box, text width=2.2cm, minimum height=1.94cm] (ck) at (0,0)
  {{\footnotesize\bfseries Checkpoint}\\[2pt] \qwen{}, full precision};
\node[selfbox, text width=3.0cm] (cs) at (3.75,0.58)
  {\textcolor{ovSelfText}{\bfseries Self traces}: the model's own reasoning on 256 math problems};
\node[wikibox, text width=3.0cm] (cw) at (3.75,-0.58)
  {\textcolor{ovWiki}{\bfseries WikiText-2}: human-written general text};
\node[selfbox, text width=2.45cm] (qs) at (7.05,0.58) {GPTQ, 3 bits $\to$\\ \textcolor{ovSelfText}{\bfseries self-calibrated}};
\node[wikibox, text width=2.45cm] (qw) at (7.05,-0.58) {GPTQ, 3 bits $\to$\\ \textcolor{ovWiki}{\bfseries WikiText-calibrated}};
\node[box, text width=2.45cm, minimum height=1.94cm] (dec) at (9.95,0)
  {{\footnotesize\bfseries Decode}\\[2pt] greedy or sampling\\[1pt] MATH-500, AIME,\\ GSM8K,\\ GPQA-Diamond};
\node[box, text width=2.75cm, minimum height=1.94cm] (len) at (13.05,0)
  {{\footnotesize\bfseries Length}\\[2pt] on problems that both models solve, against full precision decoded the same way};
\coordinate (bandtop) at (0,1.42);
\coordinate (bandbot) at (0,-0.97);
\begin{scope}[on background layer]
  \node[band, fit=(cs)(cw)(cs.north |- bandtop)(cw.south |- bandbot)] (b1) {};
  \node[band, fit=(qs)(qw)(qs.north |- bandtop)(qw.south |- bandbot)] (b2) {};
  \node[band, fit=(dec)(len)(dec.north |- bandtop)(dec.south |- bandbot)] (b3) {};
\end{scope}
\node[bandlabel] at (b1.north) {Calibration data};
\node[bandlabel] at (b2.north) {Quantization};
\node[bandlabel] at (b3.north) {Evaluation};
\draw[arr, draw=ovSelfText] (ck.east |- cs.west) -- node[above, font=\scriptsize, text=ovInk] {writes} (cs.west);
\draw[arr, draw=ovSelfText] (cs.east) -- (qs.west);
\draw[arr, draw=ovWiki] (cw.east) -- (qw.west);
\draw[arr, draw=ovSelfText] (qs.east) -- (dec.west |- qs.east);
\draw[arr, draw=ovWiki] (qw.east) -- (dec.west |- qw.east);
\draw[arr] (dec.east) -- (len.west);
\node[fit=(b1)(b2), inner sep=0pt] (b12) {};
\node[anchor=north, font=\scriptsize\itshape, text=ovInk, inner sep=1pt] at (b12.south)
  {same checkpoint, same GPTQ settings: only the calibration data differs};
\end{tikzpicture}
\caption{Study design. The checkpoint is quantized with the same GPTQ settings on its own reasoning traces or on
WikiText-2, and each model's length is compared with full precision decoded the same way, on problems both solve.}
\label{fig:overview}
\end{figure*}
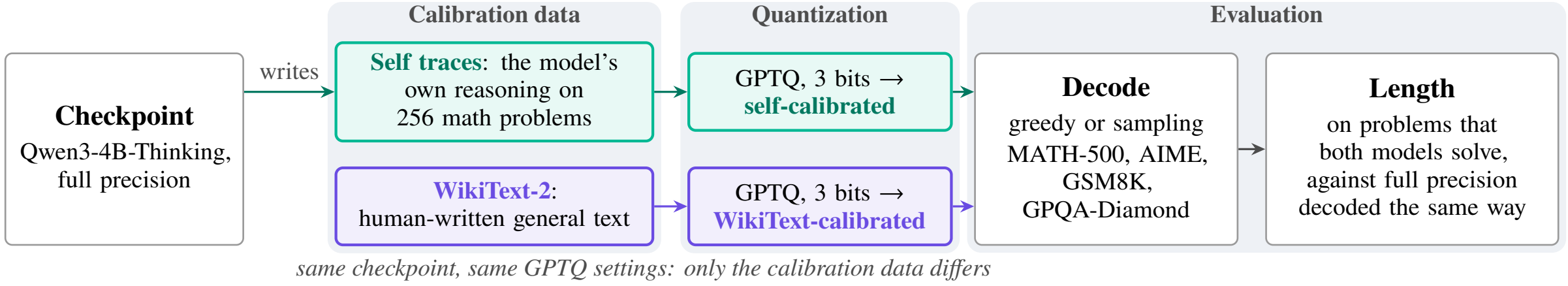

GPTQ quantizes each layer so that its output on a small calibration text changes as little as possible. The direction of the calibration effect is known: on the same checkpoint and quantizer under greedy decoding,
\citet[\S7.2]{lian2026quantizationinflates} report about 30k tokens per answer with WikiText calibration, 12k with
self-generated math traces and 8.5k in full precision, averaged over six benchmarks.

Four questions remain: whether the calibration effect survives on problems that both models solve (they check this only for quantization itself); whether calibration data or decoding, not crossed on one checkpoint in the reports we know, explains the disagreement;
how much one quantization run depends on its random calibration sample; and which property of the calibration data
(format, content or author) does the work.

We change only the calibration data. Qwen3-4B-Thinking-2507 is quantized to three bits with the same GPTQ
settings on its own reasoning traces (\emph{self-calibrated}) or on WikiText-2 (\emph{WikiText-calibrated}), decoded
greedily and by sampling (Figure~\ref{fig:overview}), and measured only on problems that both it and full precision solve. Each source is drawn five times (\emph{calibration draws}: random samples of its text). Four more sources, three other models, four bits, AWQ, GSM8K and GPQA-Diamond extend
the study.

\paragraph{Contributions}
\begin{itemize}
\item \emph{Calibration effect.} On MATH-500, WikiText calibration lengthens solved problems by \drawCmeanPct{}
relative to self traces, averaged over five draws (registered draw-0 test: \rsv{v9-main-C-pc}), and costs accuracy; with self traces, no
decoding effect is detected there. The effect recurs on GSM8K and the hybrid Qwen3-4B (one draw each). On GPQA-Diamond, at four bits and
over two draws of DeepSeek-R1-Distill-Qwen-7B (\rone) it stays within the spread between draws, and with AWQ it is not detected. Self traces still
lengthen reasoning on GSM8K (\rsv{gsm8k_samp-self-len}) and GPQA-Diamond (\rsv{gpqa_samp-self-len}; one draw each)
(\S\ref{sec:resmain}, \S\ref{sec:general}).
\item \emph{Calibration property.} Reasoning is shortest with data that have both math content and a reasoning
process, on MATH-500 and on GSM8K. Tests on MATH-500 support the role of content, but plain math text does not help on GSM8K; the
evidence on the reasoning process is descriptive. The model's own chat traces give the longest reasoning on both. There, models that write
longer reconsider more often instead of taking longer steps; on GPQA-Diamond, WikiText does the opposite (\S\ref{sec:property}, \S\ref{sec:mech}).
\item \emph{One draw is not enough.} Self-trace draws alone move MATH-500 length by about 20 points, and greedy
decoding lengthens the self-calibrated model on AIME in one exploratory draw (\S\ref{sec:resmain}, \S\ref{sec:draws}).
\end{itemize}

\section{Related Work}
\label{sec:related}

\paragraph{Length reports} For three-bit GPTQ on Qwen3-4B-Thinking-2507,
\citet{lian2026quantizationinflates} report $48.7\%$ more tokens with self-generated traces and greedy decoding, the mean of the increases on six benchmarks (not MATH-500), and $53.9\%$ on problems that both models solve. With self traces and sampling, \pilot{} found no detectable change on AIME 2025. On the original, hybrid Qwen3-4B,
RATIO~\citep{bao2026ratio} reports more than double the mean length with WikiText-2 calibration.
TempQuant~\citep{athmaram2026tempquant} reports $84\%$ of responses at the length limit. \citet{lotfi2026quantizedthinklonger} also report 4.5 times the length with AWQ
calibrated on the Pile. They trace the extra length to reflection markers favored at high-entropy positions.
\citet{alimaskina2026targeted} describe loops at two bits.

\paragraph{Quantization methods} GPTQ quantizes a linear layer column by column and corrects the
rounding error with the inverse Hessian of a layer-wise reconstruction loss~\citep{frantar2023gptq}. Other methods rescale, rotate, learn transforms or use
codebooks~\citep{lin2024awq,ashkboos2024quarot,liu2025spinquant,shao2024omniquant,tseng2024quipsharp,egiazarian2024aqlm,li2025gptaq}.
We use GPTQ, the common baseline of the studies we compare with.

\paragraph{Quantized reasoning} \citet{liu2025quantizationhurts} find that three-bit weights hurt reasoning
models, more on harder tasks and in small models. These models also write longer outputs. Calibrating GPTQ on
reasoning data instead of WikiText-2 recovers about ten points of accuracy. \citet{li2025quantizationmeetsreasoning}
report similar degradation, and \citet{zhang2026reasoningcompression} compare quantization, distillation and pruning of reasoning models. Three-bit GPTQ mostly gives long outputs without loops~\citep{almeida2026collapse}.

\paragraph{Calibration data} Both the calibration source and the random sample drawn from it change the accuracy of compressed language
models~\citep{williams2024calibration}. Text generated by the model itself~\citep{williams2025selfcalibration} or regenerated by a model of the same
family~\citep{xiao2026faq} calibrates well, and reasoning traces beat generic text for low-bit reasoning
models~\citep{wang2026ayot,choi2026laquant}. Long reasoning prefixes matter~\citep{ruan2026recap}, and several methods
weight calibration tokens~\citep{sung2025rsq,kim2025guidedquant,bao2026ratio}. Task-informed calibration changes the accuracy of three-bit GPTQ little on average~\citep{jiang2026calibration}, and at four bits, quantizing one model again moves accuracy about as much as rerunning the whole pipeline~\citep{jalaian2026noise}.
Accuracy and perplexity can miss behavioral changes of compressed models~\citep{dutta2024accuracy,jaiswal2024compressing};
we measure length. Reasoning models overthink easy problems~\citep{chen2025overthinking,sui2025stopoverthinking}, so
length depends on which problems are solved. We therefore restrict it to problems that both models solve.

\section{Study Design}
\label{sec:design}

\subsection{Measuring Reasoning Length}
\label{sec:length}

For a problem $p$ and condition $c$, let $T_c(p)$ be the mean number of generated tokens over the \emph{correct}
samples of $p$. Let $\Pstar$ be the problems on which both full precision and $c$ have a correct sample~\citep[as in][\S5]{lian2026quantizationinflates}. The
\emph{solved-problem length} of $c$ is
\begin{equation}
\Lm_c=\log\frac{\sum_{p\in\Pstar}T_c(p)}{\sum_{p\in\Pstar}T_{\mathrm{full}}(p)} ,
\label{eq:L}
\end{equation}
and we report $\exp(\Lm_c)-1$, the relative change in the length of solved problems. A model that solves fewer,
harder problems, or that runs into the token limit, therefore does not look longer. The restriction has two blind
spots: it keeps hard problems solved only through short paths, and it cannot see outputs pushed into the budget. We
therefore use a second confirmatory scale, the \emph{all-sample length} (CTIR) of
\citet{lian2026quantizationinflates}. It is the mean over problems of the mean tokens of all samples, divided by the
same for full precision, minus one. An output may use up to 32,768 generated tokens, and a truncated output counts as
wrong. We also report truncation, loops and accuracy (Table~\ref{tab:metrics}). A
model shows \emph{inflation} if the 95\% interval of its solved-problem length excludes zero and the change is at
least 10\%. It shows \emph{no inflation} if the 90\% interval lies within about $\pm10\%$ (an equivalence
test; Appendix~\ref{app:procedure}). Otherwise it is \emph{inconclusive}, a label that also covers significant shortening. Where a table averages over draws, it uses the problems that every draw solves.

\subsection{Isolating the Calibration Data}
\label{sec:isolate}

Every quantized model is compared with the full-precision (BF16) model under the same decoding rule on the same
benchmark. The main comparison uses \qwen{} on MATH-500 with one sample per problem. It crosses three models (full
precision, self-calibrated and WikiText-calibrated) with two decoding rules (greedy and recommended sampling;
Figure~\ref{fig:overview}). Only the calibration data differs between the two quantized models.

\paragraph{Planned tests} Amendment~1 fixed three contrasts on draw~0 before any of their runs; it also made MATH-500 the primary benchmark in place of AIME (Appendix~\ref{app:prereg}). The
\emph{calibration effect} compares the WikiText-calibrated with the self-calibrated model under sampling. The
\emph{decoding effect} compares greedy decoding with sampling for the self-calibrated model, each against full
precision under the same rule; it is a difference of differences, not a raw length difference. The
\emph{interaction} asks whether the decoding effect differs between the two calibration sources. Each contrast uses
the problems solved in all six runs and a paired bootstrap over problems, with a correction for testing three
contrasts~\citep{holm1979}. The same contrasts on the all-sample scale form a second family. In this main study, a contrast is \emph{claimed} only if its estimate also exceeds the noise floor of repeated full-precision runs; later tests of calibration sources, four bits, AWQ and the two-draw effect on \rone{} add a margin for the calibration draw, the others do not (Table~\ref{tab:tests}). Not claimed does not mean absent.

\paragraph{Preregistration and extensions} Later extensions, such as WikiText on \rone{}, the mixtures, AWQ and the further calibration sources and benchmarks, were registered after the main results and before their own
runs (Table~\ref{tab:changelog}); other analyses, including calibration draws 2--4, are descriptive
(Appendix~\ref{app:prereg}).

\section{Experimental Setup}
\label{sec:setup}

\begin{table*}[t]
\centering\footnotesize
\setlength{\tabcolsep}{4pt}
\restable{\begin{tabular}{@{}lrrrrrrrrrrrrr@{}}
\toprule
\multirow{2}{*}{\textbf{Calibration}} & \multirow{2}{*}{\textbf{Bits}} & \multicolumn{3}{c}{\textbf{MATH-500}} & \multicolumn{3}{c}{\textbf{AIME}} & \multicolumn{3}{c}{\textbf{GSM8K}} & \multicolumn{3}{c}{\textbf{GPQA-Diamond}} \\
\cmidrule(lr){3-5}\cmidrule(lr){6-8}\cmidrule(lr){9-11}\cmidrule(l){12-14}
 &  & Acc. & Len. & Trunc. & Acc. & Len. & Trunc. & Acc. & Len. & Trunc. & Acc. & Len. & Trunc. \\
\midrule
\multicolumn{14}{@{}l}{\emph{Sampling}} \\
\emph{Full precision} & 16 & 97.8 & 0.0 & 0.2 & 76.7 & 0.0 & 18.3 & 95.2 & 0.0 & 0.0 & 66.8 & 0.0 & 0.0 \\
Self traces & 3 & 96.3 & $-$2.9 & 0.5 & 62.5 & -- & 10.0 & 93.4 & \textbf{+45.5} & 0.0 & 49.9 & \textbf{+17.9} & 1.4 \\
WikiText & 3 & 79.6 & \textbf{+68.9} & 0.7 & 12.1 & -- & 3.3 & 92.0 & \textbf{+102.5} & 0.0 & 38.9 & \textbf{+39.1} & 9.3 \\
\midrule
\multicolumn{14}{@{}l}{\emph{Greedy}} \\
\emph{Full precision} & 16 & 97.8 & 0.0 & 0.8 & 78.3 & 0.0 & 15.0 & 95.3 & 0.0 & 0.0 & 64.1 & 0.0 & 0.5 \\
Self traces & 3 & 96.0 & $-$11.8 & 0.2 & 65.0 & -- & 8.3 & 93.9 & \textbf{+43.4} & 0.0 & 44.4 & \textbf{+29.4} & 1.0 \\
WikiText & 3 & 76.4 & \textbf{+70.6} & 7.8 & 10.0 & -- & 25.0 & 91.1 & \textbf{+106.1} & 1.1 & 35.9 & \textbf{+53.3} & 23.7 \\
\bottomrule
\end{tabular}
}
\caption{\qwen{}: accuracy (\%), change in solved-problem length against full precision (Len., \%) and truncated outputs
(Trunc., \%). MATH-500 sampling averages five calibration draws, the rest use one, so compare decoding rules in Table~\ref{tab:brief}. Bold: more than 10\% longer.
``--'': fewer than 20 shared solved problems. Intervals: Table~\ref{tab:mainci}.}
\label{tab:main}
\end{table*}

\subsection{Models and Quantization}
\label{sec:models}

The main model is \qwen{}~\citep{yang2025qwen3}. Extensions add three models: the original hybrid Qwen3-4B (\qwenh) with thinking mode on, DeepSeek-R1-Distill-Qwen-7B (\rone) and \mbox{-1.5B} (\ronesmall)~\citep{deepseek2025r1}. We withdraw the results of two further models, \roneeight{} and \rllama{}: after all analyses, we found that their tokenizers had been loaded incorrectly (Appendix~\ref{app:prereg}). We use GPTQ~\citep{frantar2023gptq} with
asymmetric weights, one scale and zero point per 128 input channels and damping 0.01, on all linear layers of the
decoder blocks. Extensions add four-bit weights and AWQ~\citep{lin2024awq}, which rescales weights by the size of their inputs before rounding. Weights are fake-quantized: they are
rounded and then stored in BF16, so every run uses the same kernels. Tables~\ref{tab:metrics} to~\ref{tab:metricsother} list all kept runs.

\subsection{Calibration Data}
\label{sec:calib}

Each model is calibrated on 128 windows of 2,048 tokens. \emph{Self} traces are generated by the full-precision model
being quantized, on 256 OpenR1-Math problems~\citep{openr1}. For \qwen{}, draw~0 reuses the released windows of
\pilot{}, so it is not independent of that report. \emph{WikiText} windows come from the WikiText-2 training
text~\citep{merity2017wikitext}. For the R1 models, \emph{NuminaMath} traces are generated in the same way on
NuminaMath-1.5 problems~\citep{numinamath15}; they are self traces on another problem source. A calibration draw is one
sample of 128 windows from a source. Later draws of the two \qwen{} sources use new traces and new window seeds.

Self traces and WikiText differ at once in format (the chat template with a reasoning span), content (mathematical
reasoning) and author (the model itself). Four further sources change these
properties separately (Table~\ref{tab:e1}). DeepSeek-R1 traces on the same problems change the author.
WikiText placed after the same math prompts, in the position of the reasoning and answer, has the format without
mathematical reasoning. Reference solutions from OpenR1-Math (written by people and edited by the dataset curators) as
plain text have the content without the format. The model's own traces on UltraChat prompts~\citep{ding2023ultrachat}
keep the author and the format without mathematical content. The check of Appendix~\ref{app:overlap} finds no
evaluation problem repeated in the calibration problems, chat prompts or WikiText; three reference-solution problems
share only an opening phrase with a MATH-500 problem and were kept. Generated traces were not checked.

\subsection{Benchmarks and Evaluation}
\label{sec:eval}

The main benchmark is MATH-500~\citep{hendrycks2021math,lightman2024verify}, with one sample per problem. AIME 2024 and 2025 (60 problems, four samples per problem under sampling)~\citep{maa_aime} are secondary. Extensions add GSM8K (1,319 problems, one sample)~\citep{cobbe2021gsm8k}, GPQA-Diamond (198 problems, four samples under sampling)~\citep{rein2024gpqa}, more calibration draws and two temperatures. We generate with vLLM
0.33.0~\citep{kwon2023vllm} and Transformers 5.20.2~\citep{wolf2020transformers}, using each model's official chat
template (Appendix~\ref{app:prompts}). Decoding is greedy or the recommended sampling ($T=0.6$, top-$p$ 0.95; top-$k$
20 for the Qwen3 models). The answer is the last \verb|\boxed{}| after the reasoning span, graded with
math-verify~\citep{mathverify}. Intervals are 95\% paired bootstrap intervals over problems; for the draw averages of Tables~\ref{tab:main} and~\ref{tab:e1} the bootstrap first resamples draws, for the registered tests it does not (Appendix~\ref{app:procedure}). Code, the
preregistration with its amendments, the decision log and per-sample results (GPQA-Diamond text withheld): \url{https://github.com/skytinstone/QWER} (branch \texttt{acl2027}).
\section{Results and Analysis}
\label{sec:results}

\subsection{Main Results}
\label{sec:resmain}
\label{sec:decoding}

WikiText calibration lengthens solved problems (Table~\ref{tab:main}), and no decoding effect is detected on MATH-500 (Table~\ref{tab:brief}).

\begin{figure}[t]
\centering
\includegraphics[width=\linewidth]{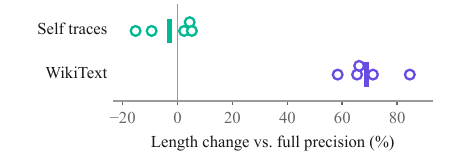}
\caption{Length change of each draw (circles) and their mean (bar) under sampling, on the \rsv{cs-both-n} MATH-500
problems that full precision and all ten draws solve.}
\label{fig:draws}
\end{figure}

\paragraph{Calibration effect} Averaged over five draws, the
WikiText-calibrated model makes solved MATH-500 problems \rsv{math_samp-wiki-len} longer than full precision
(Table~\ref{tab:main}). This holds on the problems that full precision and all ten quantized models solve (Figure~\ref{fig:draws}). Relative to self traces, the increase is
\drawCmeanPct{}: the solved-problem length of the WikiText-calibrated model divided by that of the self-calibrated
model, minus one, averaged over draws on the log scale (95\% interval over draws, then problems: \drawCciPct). We recommend quoting this gap,
although only the draw-0 test below was registered. WikiText calibration also costs accuracy: \rsv{math_samp-wiki-acc}\% on MATH-500, against \rsv{math_samp-self-acc}\% with self traces. On AIME only $12.1\%$ remains, and no calibration effect is detected on the \rsv{v9-h1-q4b-n} shared problems (Appendix~\ref{app:hyp}). Three bits also cost accuracy with self traces, 14.2 points on AIME and 16.9 on GPQA-Diamond.
For the self-calibrated model, no change is detected: \rsv{cs-both-self-len} on these \rsv{cs-both-n} shared problems, and \rsv{cs-selfonly-self-len} on the \rsv{cs-selfonly-n} that full precision and all self draws solve (Appendix~\ref{app:details}). The shared ones are easier: full precision averages \rsv{cs-both-bf-tok} tokens on them, against \rsv{cs-bfall-tok} on all it solves.

\begin{table*}[t]
\centering\footnotesize
\setlength{\tabcolsep}{4pt}
\restable{\begin{tabular}{@{}lll@{\hspace{14pt}}lll@{}}
\toprule
\textbf{Setting} & \textbf{Change (\%)} & \textbf{Claim} & \textbf{Setting} & \textbf{Change (\%)} & \textbf{Claim} \\
\midrule
\multicolumn{3}{@{}l}{\emph{WikiText against self traces}} & \multicolumn{3}{@{}l@{}}{\emph{Greedy against sampling, self traces}} \\
MATH-500, draw~0 & +99.7 [+84.5, +116.5] & yes$^{*}$ & MATH-500, draw~0 & $-$2.6 [$-$7.9, +3.2] & no \\
GSM8K & +39.1 [+33.3, +44.8] & yes$^{*}$ & MATH-500, 3 draws & $-$1.3 [$-$5.1, +2.6] & no \\
GPQA-Diamond & +18.0 [+9.3, +27.4] & yes$^{*}$ & GSM8K & $-$2.0 [$-$5.9, +1.7] & no \\
\rone, draw~0 & +24.1 [+16.6, +31.8] & yes$^{*}$ & GPQA-Diamond & +5.3 [$-$0.0, +10.9] & no \\
\rone, 2 draws & +13.8 [+8.3, +19.4] & margin & \multicolumn{3}{@{}l@{}}{\emph{New sources (2 draws) against WikiText, MATH-500}} \\
GPTQ, four bits & +4.9 [+1.1, +8.8] & margin & Reference solutions & $-$25.8 [$-$29.3, $-$22.1] & yes \\
AWQ, three bits & $-$1.6 [$-$6.2, +3.4] & no & WikiText in template & +1.3 [$-$2.4, +5.1] & no \\
\multicolumn{3}{@{}l}{\emph{Differences between effects, three bits}} & \multicolumn{3}{@{}l@{}}{\emph{New sources (2 draws) against self traces, MATH-500}} \\
AWQ against GPTQ & $-$46.2 [$-$50.8, $-$41.3] & yes & Self chat traces & +107.6 [+95.1, +121.2] & yes \\
Interaction, draw~0 & +0.5 [$-$4.6, +5.9] & no & R1 traces & +5.0 [+2.3, +7.8] & margin \\
\bottomrule
\end{tabular}
}
\caption{Registered tests of solved-problem length: change with 95\% interval over problems. ``Margin'': above zero but inside the
margin for the calibration draw, so not claimed. $^{*}$Claimed without such a margin: the effect on GPQA-Diamond would not pass it, that on \rone{} only equals it. Problem sets, $p$-values, margins and the interaction over three draws (not detected): Table~\ref{tab:tests}.}
\label{tab:brief}
\end{table*}

\paragraph{Draw-0 tests} On draw~0 the calibration effect passes the registered test on both length measures (Tables~\ref{tab:brief} and~\ref{tab:testsother}). In this draw, WikiText calibration makes solved problems twice as long as self traces do (\rsv{v9-main-C-pc}). The decoding effect is not detected, and the interaction is claimed on the all-sample scale only: there, the ratio of WikiText to self-trace length is about 9\% larger under greedy decoding, because the greedy WikiText-calibrated run truncates $7.8\%$ of its outputs and loops in $31.2\%$ (Tables~\ref{tab:main} and~\ref{tab:metrics}). Solved-problem length ignores such failures.

\paragraph{Difficulty} With WikiText, solved problems are longer than in full precision at every MATH difficulty level (Table~\ref{tab:mainci}) and in every group of problems sorted by how many WikiText draws solve them (Appendix~\ref{app:details}). On level~1 the WikiText-calibrated model still solves
\rsv{level1-wiki-acc}\% of the problems, and its solved problems are \rsv{level1-wiki-len} longer than full precision, so
failures alone do not explain the increase. On \rone{} this cannot rule out failures (Appendix~\ref{app:details}).

\begin{table*}[t]
\centering\footnotesize
\restable{\begin{tabular}{@{}llllrrrrrr@{}}
\toprule
\multirow{2}{*}{\textbf{Calibration}} & \multirow{2}{*}{\textbf{Content}} & \multirow{2}{*}{\textbf{Format}} & \multirow{2}{*}{\textbf{Author}} & \multicolumn{3}{c}{\textbf{MATH-500}} & \multicolumn{3}{c}{\textbf{GSM8K}} \\
\cmidrule(lr){5-7}\cmidrule(l){8-10}
 &  &  &  & Acc. & Len. & Trunc. & Acc. & Len. & Trunc. \\
\midrule
\multicolumn{10}{@{}l}{\emph{Math and reasoning}} \\
Self traces & math & reasoning & same model & 96.3 & $-$3.1 & 0.5 & 93.4 & \textbf{+46.1} & 0.0 \\
R1 traces & math & reasoning & other model & 95.9 & +5.4 & 0.9 & 93.6 & \textbf{+68.4} & 0.1 \\
\midrule
\multicolumn{10}{@{}l}{\emph{Only one of the two, or neither}} \\
Reference solutions & math & plain & human & 95.2 & \textbf{+27.8} & 0.5 & 93.2 & \textbf{+116.6} & 0.1 \\
Self chat traces & general & reasoning & same model & 83.0 & \textbf{+107.9} & 1.2 & 93.0 & \textbf{+208.6} & 0.0 \\
WikiText in template & general & reasoning & human & 86.3 & \textbf{+75.7} & 3.0 & 91.3 & \textbf{+140.3} & 0.0 \\
WikiText & general & plain & human & 79.6 & \textbf{+75.0} & 0.7 & 92.0 & \textbf{+105.5} & 0.0 \\
\bottomrule
\end{tabular}
}
\caption{Calibration properties (\qwen{}, three bits, sampling). Lengths use the problems every row solves
(\rsv{e1-n} and \rsv{e1g-n}), so they differ from Table~\ref{tab:main}. MATH-500 averages two draws (self traces
and WikiText five); GSM8K uses one. ``Reasoning'': chat template with a reasoning span. Bold as in Table~\ref{tab:main}.}
\label{tab:e1}
\end{table*}

\paragraph{Decoding} No decoding effect is detected on the hardest MATH-500 problems either (levels 4--5,
Appendix~\ref{app:details}). On AIME (60 problems, exploratory), greedy decoding lengthens the self-calibrated \qwen{}
relative to sampling in draw~0 (all-sample length on AIME 2025: \aimeGctir{} against \aimeSctir{}); on \rone{}, all-sample length is also higher ($+17.7\%$ against $-0.1\%$, both years; untested), with loops in $60.0\%$ of the greedy outputs (Appendix~\ref{app:details}). AIME outputs are long (full precision: \bfTokAime{} tokens per sample, against \bfTokMath{} on
MATH-500), so from one draw this is a hypothesis about long reasoning; a registered test on two more draws was not run.
No decoding effect is detected on GSM8K or, narrowly, on GPQA-Diamond ($p=\rsv{t-Dgpqa-p}$; Table~\ref{tab:tests}). Averaged over draws 0--2 on MATH-500, the 90\% intervals of the decoding effect and of the interaction (\rsv{t-GD-ciN}, \rsv{t-GI-ciN}) lie within $\pm10\%$ (descriptive).

\subsection{Which Calibration Property Matters}
\label{sec:property}
\label{sec:e1}
\label{sec:study2}

\begin{figure}[t]
\centering
\includegraphics[width=\linewidth]{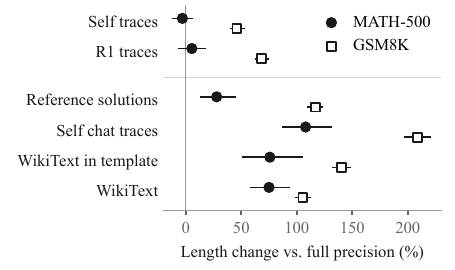}
\caption{Lengths of Table~\ref{tab:e1} with 95\% intervals (GSM8K: over problems only). Above the rule: math content
and a reasoning process.}
\label{fig:e1}
\end{figure}

Self traces and R1 traces, the only sources with both math content and a reasoning process (steps written while solving a problem, not only the template), give the shortest
reasoning on MATH-500 and on GSM8K (Table~\ref{tab:e1}, Figure~\ref{fig:e1}). Registered tests on MATH-500 cover the
role of content. The evidence on the reasoning process is descriptive: the registered $2\times2$ description of format
and content gives an interaction of \rsv{x22-I-pct} \rsv{x22-I-ci} (Appendix~\ref{app:details}), and GSM8K has one draw and no tests of these sources.

On MATH-500, four preregistered tests compare each new source, averaged over two draws, with self traces or WikiText (Table~\ref{tab:brief}). Each test allows a margin for the calibration draw (\rsv{t-EF-delta}; Appendix~\ref{app:procedure}). Two are claimed, both on content: reference solutions, plain math text, shorten reasoning relative to WikiText (\rsv{t-EK-pct}), and the model's own chat traces on general topics lengthen it relative to self traces (\rsv{t-ES-pct}). R1 traces differ from self traces by \rsv{t-EA-pct}, inside the margin, and WikiText in the chat template with a reasoning span differs from plain WikiText by \rsv{t-EF-pct}; neither is claimed. The gap between reference solutions and R1 traces is also inside the draw margin (Appendix~\ref{app:details}).

On GSM8K (draw~0, no tests; the \rsv{e1g-n} problems that full precision and every source solve), R1 traces lie
between self traces and WikiText (\rsv{e1g-r1trace-len} against \rsv{e1g-self-len} and \rsv{e1g-wiki-len}); a
\rsv{e1g-r1self-gap}\% gap on one draw is of the size that the draw alone can produce (\S\ref{sec:draws}). Self chat traces give far longer reasoning than WikiText (\rsv{e1g-selfchat-len}). Reference solutions give no shorter reasoning than WikiText (\rsv{e1g-human-len}), so the shortening by plain math on MATH-500 does not appear there.

\paragraph{Mixtures} One draw per mixture suggests that the response to mixing WikiText into the self-trace windows
is closer to a threshold than to a gradient. Three runs replace a
quarter, a half or three quarters of the self-trace windows with WikiText, from the draw-0 pools. With a quarter to
three quarters WikiText, point estimates stay within 8\% of full precision and accuracy within 2.5 points.
The registered test of a slope over the WikiText share is claimed (Table~\ref{tab:testsother}), but the 100\% endpoint carries it: the three mixtures alone show no increase, and the run with three quarters WikiText is even shorter than full precision ($-7.1\%$).

\subsection{Variation Across Calibration Draws}
\label{sec:draw}
\label{sec:draws}

On MATH-500, self-trace draws move solved-problem length by about 20 points and WikiText draws by about 30. Over five draws per source
(draws 2--4 added later), the WikiText-calibrated model lengthens solved problems by $56.4\%$ to $86.5\%$. The
self-calibrated model changes them by $-8.2\%$ to $+12.5\%$, each draw on its own problems (Table~\ref{tab:metrics}).
The ranges do not overlap, but the five self draws receive three different verdicts, and draw~0 is the shortest.

\paragraph{Draw spread} Between self draws, the standard deviation of length
is \rsv{sd-ratio} times the bootstrap standard error of one run, and far above the decoding noise floor
(Appendix~\ref{app:details}). On the shared problems, the per-draw gap between the two sources runs from \rsv{drawC-min-pct}
to \rsv{drawC-max-pct}, with draw~0 the largest. ``Twice as long'' thus holds for draw~0 only. A one-draw difference below about 24\% may therefore be calibration noise. Such are the mixtures, the calibration effect at four bits and on GPQA-Diamond, and the draw-0 effect on \rone{} (\S\ref{sec:general}).

\subsection{Other Models and Quantizers}
\label{sec:general}
\label{sec:other}

\begin{table*}[t]
\centering\footnotesize
\setlength{\tabcolsep}{4pt}
\restable{\begin{tabular}{@{}lrrrrrrrrrrrr@{}}
\toprule
 & \multicolumn{6}{c}{\textbf{Other models, GPTQ, 3 bits}} & \multicolumn{6}{c}{\textbf{\qwen{}, other settings}} \\
\cmidrule(lr){2-7}\cmidrule(l){8-13}
\multirow{2}{*}{\textbf{Calibration}} & \multicolumn{3}{c}{\textbf{\qwenh}} & \multicolumn{3}{c}{\textbf{\rone}} & \multicolumn{3}{c}{\textbf{GPTQ, 4 bits}} & \multicolumn{3}{c}{\textbf{AWQ, 3 bits}} \\
\cmidrule(lr){2-4}\cmidrule(lr){5-7}\cmidrule(lr){8-10}\cmidrule(l){11-13}
 & Acc. & Len. & Trunc. & Acc. & Len. & Trunc. & Acc. & Len. & Trunc. & Acc. & Len. & Trunc. \\
\midrule
\emph{Full precision} & 96.0 & 0.0 & 0.2 & 91.8 & 0.0 & 0.4 & 97.8 & 0.0 & 0.2 & 97.8 & 0.0 & 0.2 \\
Self traces & 95.0 & +3.3 & 0.2 & 92.2 & +3.0 & 0.2 & 96.4 & +9.1 & 1.0 & 93.2 & +7.0 & 0.2 \\
WikiText & 69.0 & \textbf{+152.9} & 16.8 & 86.4 & \textbf{+27.8} & 2.8 & 96.0 & \textbf{+14.4} & 1.4 & 90.6 & +5.3 & 0.2 \\
\bottomrule
\end{tabular}
}
\caption{MATH-500 under sampling, one calibration draw each: two other models (left) and other quantizer settings of \qwen{} (right;
GPTQ at three bits: Table~\ref{tab:main}). Lengths of each block use its own shared problems (Table~\ref{tab:mainci}). Every run,
also of \ronesmall{}: Tables~\ref{tab:metrics} and~\ref{tab:metricsmodels}. Bold as in Table~\ref{tab:main}.}
\label{tab:models}
\label{tab:quant}
\end{table*}

The calibration effect recurs on GSM8K and \qwenh{} (one draw each). On \rone{}, on GPQA-Diamond and at four bits it stays
within the draw margin, and with AWQ it is not detected.

\paragraph{Other models} On \qwenh{}, the WikiText-calibrated model is \rsv{m-q4h_w3-wiki-len} longer than full precision, and the
self-calibrated model \rsv{m-q4h_w3-self-len} (Table~\ref{tab:models}). On \rone{}, a test fixed before the WikiText run compares WikiText with self traces, and it is claimed for draw~0 (\rsv{rC-d0}; Table~\ref{tab:brief}). In draw~1 the effect falls to \rsv{rC-d1}
\rsv{rC-d1-ci} (that draw had a degenerate calibration window; Appendix~\ref{app:prereg}). The two-draw mean, \rsv{t-RC-pct} on \rsv{t-RC-n} problems, is above zero but below the draw margin (\rsv{t-RC-delta}, assuming the draw spread of \qwen{}), so
it is not claimed. Table~\ref{tab:mainci} gives the lengths against full precision.

\paragraph{Quantizer settings} At four bits, the self-calibrated model lengthens solved problems by
\rsv{m-q4b_w4-self-len} and the WikiText-calibrated one by \rsv{m-q4b_w4-wiki-len} (Table~\ref{tab:quant}). Their gap, \rsv{t-EW4-pct}, is above zero but below its margin (\rsv{t-EW4-delta}), so we limit the calibration effect to three bits. With AWQ at three bits, calibration makes no detectable difference (\rsv{t-QC-pct}; Table~\ref{tab:brief}), and the ratio of WikiText to self-trace length changes by \rsv{t-QdC-pct} \rsv{t-QdC-ci} from GPTQ to AWQ (claimed). Our AWQ is thus far less sensitive to the calibration data; we do not test why.

\paragraph{Benchmarks} On GSM8K and GPQA-Diamond under sampling, WikiText calibration lengthens solved problems
relative to self traces by \rsv{t-Cgsm8k-pct} and \rsv{t-Cgpqa-pct}. Both are claimed (Table~\ref{tab:brief}), but these tests were registered without a draw margin, and the GPQA-Diamond effect is below the
\rsv{mg-11-inc} that we require of one-draw contrasts on MATH-500. It also holds on the \rsv{gpqa-sens-n} problems that full precision solves in
at least three of four samples (Appendix~\ref{app:details}). Both benchmarks use draw~0, which has the largest calibration effect of the
five on MATH-500. Self traces do not prevent inflation there: the self-calibrated model is \rsv{gsm8k_samp-self-len} and
\rsv{gpqa_samp-self-len} longer than full precision (Table~\ref{tab:main}).

\subsection{How the Reasoning Gets Longer}
\label{sec:mech}

\paragraph{Segments} On MATH-500 and GSM8K, all \rsv{seg-infl-n} runs with inflation write more reasoning segments, and shorter ones (\rsv{seg-pe-word} by point estimate only; Figure~\ref{fig:decomp} shows part of them): they reconsider more often instead of taking longer steps. On GPQA-Diamond, WikiText calibration instead gives fewer, longer segments (Appendix~\ref{app:details}). We split the reasoning span (the text before the first \texttt{</think>}) wherever a
sentence or paragraph opens with a reflection marker (\emph{wait}, \emph{hmm}, \emph{alternatively}, \emph{let me
double-check}, \ldots). Length in characters then splits exactly into the number of segments and their mean length
(Appendix~\ref{app:details}). The WikiText-calibrated \qwen{} writes \rsv{seg-wiki-x} times as many segments, each \rsv{seg-wiki-short} shorter.
This agrees with
the reflection-marker mechanism of \citet{lotfi2026quantizedthinklonger}, which we do not re-derive. Runs without inflation also gain segments, so the count does not mark inflation (Appendix~\ref{app:details}).

Neither the KL divergence from full precision nor a weight-level error measure fixed in advance explains length
beyond the calibration source (Appendix~\ref{app:more}).

\section{Discussion}
\label{sec:discussion}

\paragraph{Reports on this checkpoint} On AIME 2025 the values of both \citet{lian2026quantizationinflates} and \pilot{} fall inside our intervals. On GSM8K our greedy self-trace run lies above that of \citeauthor{lian2026quantizationinflates}
(\rsv{prior-gsm8k-ctir} against $+27.8\%$; Appendix~\ref{app:details}). Our data do not establish why the two reports
differ: decoding could explain it on AIME (\S\ref{sec:resmain}), and so could their calibration samples, since five self
draws span about 20 points on MATH-500 (\S\ref{sec:draws}).

\paragraph{Reports on other settings} RATIO calibrates on WikiText and reports $+132\%$ in mean length. Our closest setting, the
WikiText-calibrated \qwenh{}, gives $+170\%$ in all-sample length, a related but different measure. \citet{lotfi2026quantizedthinklonger} report $+32\%$ for \ronesmall{} with self
NuminaMath traces. Our matching run (Table~\ref{tab:metricsmodels}) is similar on all samples ($+40.8\%$), but it comes with truncation, loops and lost
accuracy, and its solved problems change by only $+7.1\%$. With AWQ at three bits, our solved problems change by \rsv{m-q4b_a3-self-len} with self traces and \rsv{m-q4b_a3-wiki-len} with WikiText (Table~\ref{tab:quant}). \citet{lian2026quantizationinflates} report $+276\%$ over six benchmarks ($+34\%$ on GSM8K) for AWQ on the same checkpoint, and \citet{lotfi2026quantizedthinklonger} 4.5 times the length on \ronesmall{} with the Pile. Benchmarks and implementation (Appendix~\ref{app:procedure}) differ too, and we do not know what explains the gaps.

\paragraph{Hidden cost} Over the \rsv{v20-acc-n} quantized MATH-500 runs under recommended sampling (Tables~\ref{tab:metrics}
and~\ref{tab:metricsmodels}; each draw counts once), accuracy falls as length grows: the rank correlation is \rsv{v20-acc-rho}, as in
\citet{lotfi2026quantizedthinklonger} ($-0.73$). The answer-level risk analysis of \citet{lee2026redline} passes a
configuration if a test certifies that it newly fails less than $10\%$ of the problems ($\alpha=0.10$; Appendix~\ref{app:more}). Of our \rsv{v20-risk-n} configurations, \rsv{v20-risk-pass} pass; their length changes by \rsv{v20-risk-lmin} to \rsv{v20-risk-lmax}. The upper end, \rone{} with WikiText, passes narrowly
($p=\rsv{riskph-p10}$ at test level 0.10) and was added post hoc; at $\alpha=0.05$, the \rsv{v20-risk05-pass} that pass stay between
\rsv{v20-risk05-lmin} and \rsv{v20-risk05-lmax}. Outside this analysis, reference solutions in draw~0 newly fail only
\rsv{v20-ref0-loss} of the problems at \rsv{v20-ref0-len} length, so a low answer-level risk does not bound length.
Longer reasoning can also cancel the saving that quantization is meant to bring: in a memory-traffic estimate, the WikiText-calibrated model of
draw~0 reads \rsv{serve-samp-W3-wiki-b256} times the bytes per correct answer of full precision at batch 256 (Appendix~\ref{app:more}).

\paragraph{Recommendations} For math tasks, calibrate on math reasoning traces, the model's own or another reasoning model's (\S\ref{sec:property}), but do not assume that this prevents inflation or the loss of accuracy on hard benchmarks (Table~\ref{tab:main}). If generic text is needed, one draw per mixture suggests that a quarter of self traces may be enough. Quantize more than once and compare configurations over draws. Decode as recommended,
and test long-output tasks under the decoding rule that will be served. Report the calibration data and draw, length
on solved problems and on all samples, truncation, loops and accuracy.

\section{Conclusion}
\label{sec:conclusion}

How long a three-bit GPTQ model reasons depends on the text it is calibrated on and on the random sample drawn from that
text. On MATH-500, WikiText lengthens solved problems by \drawCmeanPct{} over the model's own traces, averaged over five
draws, and costs accuracy. The effect recurs on GSM8K and the hybrid Qwen3-4B; on GPQA-Diamond and \rone{} it stays inside the draw margin, and with
AWQ it is not detected. Reasoning was shortest with texts that have both math content and a reasoning process, but these do not remove the increase on GSM8K, where plain math text does not shorten reasoning either. With self traces, the draw alone moves MATH-500
length by about 20 points. Most of this evidence comes from one model. For math tasks, calibrate on math reasoning traces, quantize more than
once, and report length on solved problems together with the calibration draw.

\section*{Limitations}

\paragraph{Scope} The claims rest mainly on one model, \qwen{}, and one quantizer, GPTQ. All models belong to the Qwen family; the registered test on \rllama{} is withdrawn. Beyond \qwen{} and GPTQ, registered tests cover \rone{} and AWQ (Table~\ref{tab:brief}); the other models are described only, and differences between models cannot be traced to one property. The sources of Table~\ref{tab:e1} change content, format and author on \qwen{}
only, and no test covers content and reasoning process together (\S\ref{sec:property}). Content is tested only on math benchmarks, so we cannot separate math content from a match between calibration and test domain. Other content may help too: in \citet[Table~12]{lian2026quantizationinflates}, self-generated code traces give 13\% fewer tokens than math traces on AIME 2025 and 60\% more on GSM8K. Other quantizers, activation or
KV-cache quantization and open-ended tasks are untested. Self traces do not prevent inflation on every benchmark (\S\ref{sec:general}). WikiText calibration also lowers accuracy, so longer reasoning and
failure can go together.

\paragraph{Sample size and draws} MATH-500 has one sample per problem, so small effects can go undetected; AIME has 60
problems. The registered tests resample problems only, so draw variation enters through the margin, where one is set; the mixture, four-bit, AWQ, GSM8K, GPQA-Diamond and \qwenh{} runs rest on one calibration draw. Of these, only the calibration effects on GSM8K and \qwenh{} and the difference between AWQ and GPTQ are larger than what the draw alone can produce on MATH-500 (\S\ref{sec:draws}).

\paragraph{Measurement} $\Lm$ covers correct samples only; CTIR and truncation cover the cost per query. Weights are
rounded but stored in BF16, so we measure tokens, not low-bit kernel speed; serving costs are modeled.
GPU kernels are not bitwise deterministic; the greedy repeat measures this variation (Table~\ref{tab:metrics}).

\paragraph{Prior settings} Our runs are not replications of the earlier reports. \citet{lian2026quantizationinflates} do not give the number and length of their
calibration samples, our hardware and software differ, and \qwenh{} uses our quantization, not that of RATIO or TempQuant. \qwenh{} is also a
different model version from \qwen{}, so differences between the two are not calibration effects.

\section*{Ethical Considerations}

This work studies the efficiency of open-weight language models on public mathematics and science benchmarks. It involves no human
subjects and no personal data. Quantized models can fail on inputs their full-precision versions handle; our risk
analysis is meant to make such losses measurable before deployment. The use of AI assistants is stated in the Acknowledgments.
The Qwen3 models and OpenR1-Math and NuminaMath-1.5 are released under Apache-2.0, the DeepSeek-R1 distilled models under MIT, GSM8K and UltraChat~200k under MIT,
GPQA-Diamond under CC BY 4.0 (gated; we do not redistribute its questions or our outputs on them) and WikiText under
CC BY-SA 3.0; the dataset cards of MATH-500 and of the AIME sets we use state no license.
We use all of them for non-commercial research, consistent with their intended use.

\section*{Acknowledgments}

We thank an external reader for detailed feedback on an earlier draft, in particular on the choice of
benchmarks and the presentation of the results.

We used AI assistants to write and edit code, to search the literature, and to draft and edit text; all experimental design decisions, analyses and claims were checked by the author.

\bibliographystyle{plainnat}\bibliography{references}

\appendix
\clearpage\onecolumn
\titleformat{\section}{\normalfont\Large\bfseries\centering}{\thesection.}{0.6em}{}%
\makeatletter
\let\apporigfigure\figure \let\endapporigfigure\endfigure
\let\apporigtable\table \let\endapporigtable\endtable
\setcounter{topnumber}{4}\setcounter{bottomnumber}{4}\setcounter{totalnumber}{6}
\renewcommand{\topfraction}{0.9}\renewcommand{\bottomfraction}{0.8}\renewcommand{\textfraction}{0.07}
\renewcommand{\floatpagefraction}{0.85}
\setlength{\@fptop}{0pt}\setlength{\@fpsep}{18pt plus 2pt}\setlength{\@fpbot}{0pt plus 1fil}
\renewenvironment{figure}[1][]{\apporigfigure[!htbp]\centering\begin{minipage}{0.62\linewidth}\small}{\end{minipage}\endapporigfigure}
\renewenvironment{table}[1][]{\apporigtable[!htbp]\centering\begin{minipage}{0.8\linewidth}\small}{\end{minipage}\endapporigtable}
\renewenvironment{figure*}[1][]{\apporigfigure[!htbp]\small}{\endapporigfigure}
\renewenvironment{table*}[1][]{\apporigtable[!htbp]\small}{\endapporigtable}
\makeatother

\makeatletter
\renewcommand{\paragraph}[1]{\@startsection{paragraph}{4}{\z@}{1.0ex plus 0.4ex minus .2ex}{-0.6em}{\normalsize\bfseries}*{#1.}}
\makeatother
\paragraph{Notation} Full precision is the BF16 model; self traces and WikiText also name the three-bit GPTQ models
calibrated on them. $C$, $D$ and $I$ are the calibration effect, the decoding effect and the interaction
(Eq.~\ref{eq:contrasts}); T1 (\rone{}, draw~0), T2 (slope in the WikiText share) and T3 (segment count) are the tests of the second study. The repository (\S\ref{sec:eval}) holds the per-sample results, the preregistration with every
amendment and the decision log.

\section{Preregistration and Change Log}
\label{app:prereg}

\paragraph{Original plan} The preregistration (hypotheses, length metric, verdict rules, AIME as the primary benchmark)
was committed before any evaluation output existed. It is commit \texttt{034fcdb}; Amendments 1 to 7, 9 and 10 are \texttt{d76e356}, \texttt{b720e7e}, \texttt{b472739}, \texttt{df7f09e}, \texttt{23043c3}, \texttt{3bea4cf}, \texttt{ec673ee}, \texttt{80cd21e} and \texttt{81a7461}. It stated four hypotheses on AIME: H0, \rone{} inflates with self traces
under sampling while \qwen{} does not; H1, WikiText inflates more than self traces in both models; H2, greedy decoding
inflates more than sampling in both models; H4, a description of where errors go (the file has no H3). Still before any output, we added the
answer-level risk analysis with the MATH-500 runs it needs, and fixed the NuminaMath-1.5 subset and the token weights of
the KL-weighted variant.

\paragraph{Amendments 1 and 2} The first runs did not store generated text, so we stopped them. Two \qwen{}
full-precision AIME runs had finished by then. Their accuracy and length were not analyzed before the amendment,
although the progress screen of the run monitor may have shown their running accuracy; they serve as the AIME
references, without loop metrics, and every unfinished run was repeated from the beginning. Amendment~1, committed
before any affected run, governs this paper. It makes MATH-500 primary and AIME secondary, fixes the tests of
\S\ref{sec:isolate}, the equivalence rule and the noise floor, and turns H0 to H2 into descriptions
(Appendix~\ref{app:hyp}). Its reasons were the published calibration details of
\citet{lian2026quantizationinflates}, who use self-generated traces as \pilot{} did, and the reports of RATIO, whose calibration differs, and of TempQuant, which does not state its calibration data. Amendment~2, committed before any confirmatory run, adds the all-sample family,
the decision rule of Appendix~\ref{app:procedure}, the greedy repeat and calibration draw~1. A power simulation recorded before any result gave minimum detectable effects of about 0.21
($D$), 0.15 ($C$) and 0.21 ($I$) on the log scale at 80\% power; under a true effect of zero, the equivalence rule
returned ``no inflation'' only about 56\% of the time.

\paragraph{Withdrawn runs} Nine runs on two models are withdrawn: \roneeight{} (DeepSeek-R1-0528-Qwen3-8B; four runs of the first
registration) and \rllama{} (DeepSeek-R1-Distill-Llama-8B; the five runs of Amendment~10). Transformers 5.20.2 loads their tokenizers with
a wrong class: the prompts lost their spaces and line breaks, and the outputs were stored with a placeholder symbol for each space, so
correct answers that contain a space were graded as wrong. The self traces that calibrated \rllama{} had the same fault. Our check of each
prompt against the official template compares text, not token identifiers, and missed it; we found it after all analyses, because the full-precision accuracy of \rllama{} on MATH-500 ($74.6\%$) was far below the published $89.1\%$~\citep{deepseek2025r1}. Before the withdrawal, \roneeight{} had shown an inflation of $45.1\%$ with self traces (reported in version~2 of this preprint), and the registered test on \rllama{} could not be computed, because the WikiText model of draw~0 solved no problem. The other four models are not affected: their stored answers and calibration windows contain ordinary spaces, and the accuracies of \rone{} and \ronesmall{} ($91.8\%$ and $85.4\%$) are close to the published ones ($92.8\%$ and $83.9\%$). No claim rests on the withdrawn runs. This version does not repeat them; their records stay in the repository.

\paragraph{During the runs} All 49 runs of the first registration were made; a further tier (eight-sample
AIME repeats, round to nearest on AIME) was planned but not run. Quantizing \rone{} on self traces stopped when the
Cholesky factorization of a Hessian failed. The fix, added before any quantized output of \rone{} existed, repeats the
factorization in double precision and raises the damping only if that also fails. For draw~1 (Amendment~5) all attempts
failed. One of its 128 windows repeats a single token 2,048 times, because one self trace fell into a loop; the window
rule keeps it. Before this run produced any output, and before the values of Amendments 4 and 5 were opened, the fix was
extended: the Hessian of a failing layer is collected again in double precision. Whether the window explains the smaller
effect of draw~1 (\S\ref{sec:general}) is unknown; the draw is kept in every analysis. The first registration and the
second study used 92.3 A100 GPU-hours (setup and idle time excluded); the runs of Amendments 4 to 10 are not included in this count, because their step logs were not kept.

\paragraph{After unblinding} The confirmatory analysis was run once, after all its runs had finished, and its decisions
were not changed. Added later, and exploratory or post hoc: calibration draws 2--4, the draw-averaged gap and the variance between draws (\S\ref{sec:resmain}, \S\ref{sec:draws}); the breakdown by MATH level; the decoding contrasts on AIME 2025 and on MATH levels 4--5 (\S\ref{sec:decoding}); the segment and divergence analyses of \S\ref{sec:mech}, except T3; the comparison with \citet{lian2026quantizationinflates} by benchmark and the
accuracy and risk summaries (\S\ref{sec:discussion}); and the shared problem sets of Tables~\ref{tab:main}, \ref{tab:e1} and~\ref{tab:quant}. Further tests were registered before any of their own runs (Table~\ref{tab:changelog}).
Tables~\ref{tab:metrics} to~\ref{tab:metricsother} list every finished run that is not withdrawn. The word ``claimed'' is used only for registered tests.

\begin{table*}[tp]
\centering\footnotesize
\setlength{\tabcolsep}{4pt}
\begin{tabular}{@{}p{0.105\textwidth}p{0.21\textwidth}p{0.25\textwidth}p{0.265\textwidth}>{\raggedright\arraybackslash}p{0.085\textwidth}@{}}
\toprule
\textbf{Amendment} & \textbf{Results already seen} & \textbf{Adds} & \textbf{Tests} & \textbf{Reported} \\
\midrule
3 (Dec 20) & the first study & \rone{} with WikiText; \qwen{} with WikiText shares of 25, 50 and 75\%; round to nearest
& T1--T3 with Holm correction and a claim rule & \S\ref{sec:property}, \S\ref{sec:general}, App.~\ref{app:details} \\
4 (Dec 28) & the first and second studies and the exploratory runs; none of its own windows or models
& the four calibration sources (draws 0 and 1); four-bit WikiText; the $2\times2$ on GSM8K and GPQA-Diamond & $C$ and
$D$ on each new benchmark (Holm over four); five source contrasts with a margin for the calibration draw (Holm over
five) & \S\ref{sec:resmain}, \S\ref{sec:property}, \S\ref{sec:general} \\
5 (Dec 28) & as for 4 & AWQ with self traces and WikiText; greedy runs of draws 1 and 2; a second \rone{} draw & AWQ
calibration effect and its difference from GPTQ; draw-averaged decoding effect and interaction; calibration effect on
\rone{} (Holm over five) & \S\ref{sec:resmain}, \S\ref{sec:general} \\
6 (Dec 28) & as for 4 & AIME runs of self-trace draws 1 and 2 & decoding effect on AIME & not run \\
9 (Dec 28) & as for 4 & the four calibration sources on GSM8K & none (descriptive) & \S\ref{sec:property} \\
7 (Dec 29) & as for 4; the lengths of the four sources still masked and no error ratio computed & the
calibration-weighted error ratio $R$ on held-out reasoning activations for 22 settings & ordering checks within the
draws and an exact permutation test over the four sources & App.~\ref{app:more} \\
10 (Dec 29) & as for 4, and every run of Amendments 4 and 5 & \rllama{} at full precision and three bits with self traces and WikiText (draws 0 and 1) & two-draw calibration effect $L_C$ with a margin for the calibration draw & withdrawn \\
\bottomrule
\end{tabular}
\caption{Amendments registered after unblinding, in the order committed and numbered as in the preregistration file
(number 8 was not committed). Every row was committed before any of its own runs or measurements existed.}
\label{tab:changelog}
\end{table*}

\section{Overlap Check and Prompts}
\label{app:overlap}
\label{app:prompts}

\paragraph{Overlap} Calibration and evaluation problems were compared after normalization (lower case; math markup,
sizing commands and whitespace removed). A pair is flagged on exact match or when at least 50\% of the character
13-grams of the shorter text occur in the other. Before the main runs, the 256 OpenR1-Math and 256 NuminaMath-1.5 problems were compared with MATH-500 and AIME; one NuminaMath problem was flagged (a common phrasing) and replaced. After the runs, the check was extended to GSM8K, GPQA-Diamond, the 2,100 OpenR1-Math problems of the reference solutions, the 397 chat prompts and the WikiText-2 training text. Three of the 2,100 problems share only an opening phrase with a MATH-500 problem and were kept; nothing else was flagged, and no evaluation problem has more than 28\% of its 13-grams in WikiText. Generated responses were not checked.

\paragraph{Prompts} Every model gets the same instruction, ``Please reason step by step, and put your final answer within
\verb|\boxed{}|.'', after the problem for \qwen{} and \qwenh{} (thinking mode on) and before it for the R1 models. There
is no system prompt. The official chat template opens the reasoning tag, except for \qwenh{}, where the model writes it; a run stops if the rendered prompt differs from the tokenizer's own template. GPQA-Diamond adds its four
options, labeled (A) to (D) in one fixed random order per question, and the line ``Answer with the letter of the correct
option.''; an answer is correct if the last stand-alone letter A--D in the extracted final answer is that of the correct
option.

\section{Implementation and Statistical Procedure}
\label{app:procedure}

\paragraph{Quantization and grading} Our GPTQ implementation in PyTorch follows the reference algorithm of
\citet{frantar2023gptq}: natural column order without activation ordering, damping of
0.01 times the mean diagonal of the Hessian, and group scales computed from the error-updated weights. The Hessians of
all linear layers of a decoder block are collected in one forward pass on the outputs of the already quantized blocks.
Given the same Hessian, it reproduces the outputs of the authors' public implementation exactly on CPU (seven random
layers at three and four bits); it normalizes the Hessian per token rather than per sequence, which changes outputs only
through floating-point rounding. Every run uses one A100 80\,GB GPU and 256 concurrent sequences (greedy repeats: 16; only $1.8\%$ of the \qwen{} outputs then stay identical). If the reasoning span is not closed, the last \verb|\boxed{}| of the whole output counts. Grading falls back to normalized string and numeric comparison when math-verify fails to parse or match.

\paragraph{AWQ} Our AWQ follows \citet{lin2024awq} under fake quantization. The weight columns of each linear layer are
scaled by $s=\overline{|x|}^{\,a}$ (normalized), with the mean absolute activation taken on the same 128 windows as GPTQ
and $a$ searched over $0, 0.05, \ldots, 1$; the clipping of each group's maximum is then searched over shrink factors
from 0 to 45\%, except in the query and key projections. It differs from the reference implementation in three ways:
each linear layer is searched on its own, including layers that share an input; both searches minimize the output
reconstruction error on the calibration second moment instead of module outputs on sampled tokens; and each block
receives the outputs of the already quantized blocks.

\paragraph{Calibration sources} Self traces are generated with at most 16,384 tokens, $T=0.6$ and top-$p$ 0.95 on 256
OpenR1-Math problems. Each of the four further sources is a token stream from which the 128 windows are drawn with the
window seed of the draw. R1 traces are the first DeepSeek-R1 generation stored in OpenR1-Math-220k for each of the same
256 problems, placed after the prompt of \qwen{}. Reference solutions are the problem and its solution as plain text (\rsv{cs4-human-d0-items} problems). WikiText in the template puts WikiText-2 tokens
after the prompt of each problem, as many as in its draw-0 self trace; if that trace was not truncated,
``\verb|</think>|'' is placed at 90\% of that length. Self chat traces are generated by \qwen{} with the settings of the
self traces on first-turn prompts of the UltraChat~200k test split without math or code markers (\rsv{cs4-selfchat-d0-items} prompts in draw~0, \rsv{cs4-selfchat-d1-items} in draw~1). Draw~1 changes only the window seed, so the two draws of R1 traces and of reference solutions share their texts; self chat traces are sampled again, and WikiText in the template starts later in its stream.

\paragraph{Intervals and verdicts} Every interval of $\Lm$ is a paired percentile bootstrap~\citep{efron1979} over the
problems in $\Pstar$ (10,000 resamples, seed 0). In Tables~\ref{tab:main}, \ref{tab:e1} and~\ref{tab:quant}, the lengths of a block (one benchmark, decoding rule, model, quantizer and bit width) are computed on the problems that full precision and every quantized model of that block solve. Where draws are averaged, $\bar\Lm$ is the mean of Eq.~\ref{eq:L} over the draws of a source, and its
interval is a two-stage bootstrap that resamples the draws of each source and then the problems; between random seeds,
its ends move by about half a point. No value is given for fewer than five problems, and
Tables~\ref{tab:main}, \ref{tab:e1} and~\ref{tab:quant} show ``--'' below 20. ``No inflation'' is an equivalence test by two one-sided
tests: the 90\% interval must lie between $-9.1\%$ and $+10\%$ ($\pm\log 1.1$). ``Inconclusive'' is not evidence of no inflation.

\paragraph{Contrasts} With $\Lm_{x,d}$ the length effect of three bits calibrated on $x$ under decoding $d$ (g greedy, s
sampling),
\begin{equation}
\begin{aligned}
C &= \Lm_{\mathrm{wiki},\mathrm{s}}-\Lm_{\mathrm{self},\mathrm{s}},\qquad
D = \Lm_{\mathrm{self},\mathrm{g}}-\Lm_{\mathrm{self},\mathrm{s}},\\
I &= (\Lm_{\mathrm{wiki},\mathrm{g}}-\Lm_{\mathrm{wiki},\mathrm{s}})-(\Lm_{\mathrm{self},\mathrm{g}}-\Lm_{\mathrm{self},\mathrm{s}}).
\end{aligned}
\label{eq:contrasts}
\end{equation}
All terms use the problems with a correct sample in all six runs. The per-contrast sets, which need only the runs of one
contrast, serve as a check. The two-sided bootstrap $p$-values (10,000 resamples of the problems; the calibration draws stay fixed, here and in every later test) are corrected with Holm's procedure at $\alpha=0.05$. The second family replaces each $\Lm$ by the log ratio
of mean tokens over \emph{all} samples (CTIR), which counts failed and truncated outputs, and is corrected separately.

\paragraph{Decision rule} On each scale, a contrast is claimed if (a) Holm rejects it on the common set, (b) the
per-contrast set gives the same decision and sign, and (c) its absolute estimate exceeds the noise floor. The floor is
the change seen when full precision is run again: sampling with new seeds for $C$, and the larger of that and a greedy
repeat with 16 instead of 256 concurrent sequences for $D$ and $I$. If the two sets disagree, the contrast is reported as
inconsistent. No equivalence test is defined for the contrasts.

\paragraph{Draw margin} The bootstrap over problems does not cover variation between calibration draws. The tests with a
margin in Table~\ref{tab:tests} are therefore claimed only if Holm rejects them and
$|\text{estimate}|>\delta=1.96\,\sigma\sqrt{1/n_a+1/n_b}$ on the log scale, with $n_a$ and $n_b$ the numbers of draws on
the two sides. $\sigma=\rsv{mg-sigma}$ is the pooled standard deviation of $\Lm$ over draws 0--4 of \qwen{} on MATH-500 (each draw on its own problems), fixed before these runs. For an increase, $\delta$ is \rsv{mg-25-inc} for two against five draws, \rsv{mg-22-inc} for two
against two and \rsv{mg-11-inc} for one against one; for a decrease, \rsv{mg-25-dec}, \rsv{mg-22-dec} and
\rsv{mg-11-dec}. For AWQ against GPTQ, a difference of two contrasts, the variances of all four sides add ($1+1+1/5+1/5$ under the root): \rsv{mg-awq-inc} (\rsv{mg-awq-dec} for a decrease). For the R1 models we
assume the same $\sigma$, which we have not measured for them. The tests of the main study, of Amendment~3, of the two added benchmarks and over draws 0--2 were registered without a margin.

\begin{figure}[tp]
\begin{minipage}[c]{0.54\linewidth}
\centering
\includegraphics[width=\linewidth]{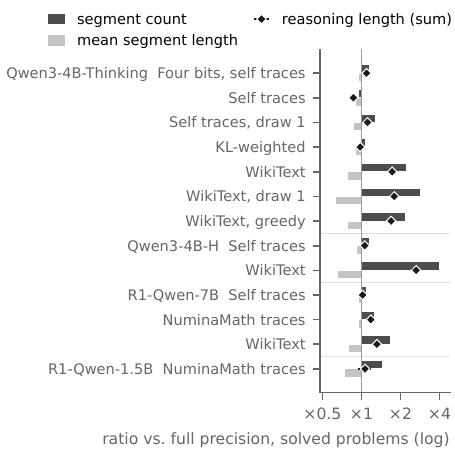}
\end{minipage}\hfill
\begin{minipage}[c]{0.40\linewidth}
\caption{Reasoning length on MATH-500 against full precision (black, 95\% interval), split into segment count (dark)
and mean segment length (light).}
\label{fig:decomp}
\end{minipage}
\end{figure}

\begin{table*}[tp]
\centering\footnotesize
\setlength{\tabcolsep}{4pt}
\restable{\begin{tabular}{@{}llrlrrl@{}}
\toprule
\textbf{Contrast} & \textbf{Setting} & \textbf{$n$} & \textbf{Length change (\%)} & \textbf{$p$} & \textbf{Margin} & \textbf{Result} \\
 & & & \textbf{[95\% interval]} & & \textbf{(\%)} & \\
\midrule
\multicolumn{7}{@{}l}{\emph{Main study, draw~0, MATH-500 (347 shared problems; Holm over three)}} \\
WikiText vs.\ self traces & calibration & 347 & +99.7 [+84.5, +116.5] & $<$0.001 & -- & \textbf{claimed} \\
Greedy vs.\ sampling & decoding & 347 & $-$2.6 [$-$7.9, +3.2] & 0.365 & -- & not detected \\
Interaction & both & 347 & +0.5 [$-$4.6, +5.9] & 0.845 & -- & not detected \\
\midrule
\multicolumn{7}{@{}l}{\emph{Five draws, MATH-500 (not registered; two-stage interval)}} \\
WikiText vs.\ self traces & draws 0--4 & 313 & +73.9 [+55.9, +96.0] & -- & -- & -- \\
\midrule
\multicolumn{7}{@{}l}{\emph{Second study, \rone{} (Amendment 3; Holm over three with T2 and T3 of Table~\ref{tab:testsother})}} \\
WikiText vs.\ self traces & draw~0 & 412 & +24.1 [+16.6, +31.8] & $<$0.001 & -- & \textbf{claimed} \\
\midrule
\multicolumn{7}{@{}l}{\emph{Benchmarks (Amendment 4; Holm over four)}} \\
WikiText vs.\ self traces & GSM8K & 1{,}180 & +39.1 [+33.3, +44.8] & $<$0.001 & -- & \textbf{claimed} \\
WikiText vs.\ self traces & GPQA-Diamond & 93 & +18.0 [+9.3, +27.4] & $<$0.001 & -- & \textbf{claimed} \\
Greedy vs.\ sampling & GSM8K & 1{,}196 & $-$2.0 [$-$5.9, +1.7] & 0.314 & -- & not detected \\
Greedy vs.\ sampling & GPQA-Diamond & 74 & +5.3 [$-$0.0, +10.9] & 0.051 & -- & not detected \\
\midrule
\multicolumn{7}{@{}l}{\emph{Calibration data (Amendment 4; MATH-500, two draws, four bits one; Holm over five)}} \\
R1 traces vs.\ self traces & author & 451 & +5.0 [+2.3, +7.8] & $<$0.001 & 13.6 & within margin \\
Self chat traces vs.\ self traces & content & 373 & +107.6 [+95.1, +121.2] & $<$0.001 & 13.6 & \textbf{claimed} \\
Reference solutions vs.\ WikiText & content & 313 & $-$25.8 [$-$29.3, $-$22.1] & $<$0.001 & 13.6 & \textbf{claimed} \\
WikiText in template vs.\ WikiText & format & 304 & +1.3 [$-$2.4, +5.1] & 0.491 & 13.6 & not detected \\
WikiText vs.\ self traces & GPTQ, four bits & 471 & +4.9 [+1.1, +8.8] & 0.013 & 24.1 & within margin \\
\midrule
\multicolumn{7}{@{}l}{\emph{Amendment 5 (MATH-500; Holm over five; \rone{} averaged over draws 0--1)}} \\
WikiText vs.\ self traces & AWQ, three bits & 438 & $-$1.6 [$-$6.2, +3.4] & 0.529 & 24.1 & not detected \\
AWQ effect vs.\ GPTQ effect & three bits & 309 & $-$46.2 [$-$50.8, $-$41.3] & $<$0.001 & 26.6 & \textbf{claimed} \\
Greedy vs.\ sampling & draws 0--2 & 453 & $-$1.3 [$-$5.1, +2.6] & 0.513 & -- & not detected \\
Interaction & draws 0--2 & 284 & $-$2.3 [$-$5.8, +1.2] & 0.202 & -- & not detected \\
WikiText vs.\ self traces & \rone & 394 & +13.8 [+8.3, +19.4] & $<$0.001 & 16.5 & within margin \\
\midrule
\multicolumn{7}{@{}l}{\emph{\rllama{} (Amendment 10; MATH-500; single test)}} \\
WikiText vs.\ self traces & draws 0--1 & -- & -- & -- & 16.5 & withdrawn \\
\bottomrule
\end{tabular}
}
\caption{Every registered length contrast, and the five-draw gap of \S\ref{sec:resmain}: ratio minus one with a 95\%
paired bootstrap interval on $n$ shared problems; each registered group is one Holm family. Margin:
Appendix~\ref{app:procedure}, given as an increase (the log margin is symmetric; ``--'': none). ``Within margin'': differs from zero but inside the margin. ``Not detected'': not rejected. ``Claimed'' with margin ``--'': the calibration draw was not tested; the GPQA-Diamond effect would miss a margin of \rsv{mg-11-inc}. Withdrawn: Appendix~\ref{app:prereg}.}
\label{tab:tests}
\end{table*}

\begin{table*}[tp]
\centering\footnotesize
\setlength{\tabcolsep}{4pt}
\restable{\begin{tabular}{@{}llrlrl@{}}
\toprule
\textbf{Contrast} & \textbf{Setting} & \textbf{$n$} & \textbf{Estimate [95\% interval]} & \textbf{$p$} & \textbf{Result} \\
\midrule
\multicolumn{6}{@{}l}{\emph{Main study, all-sample length, draw~0 (all 500 problems; Holm over three)}} \\
WikiText vs.\ self traces & calibration & 500 & +74.0 [+63.3, +86.0]\,\% & $<$0.001 & \textbf{claimed} \\
Greedy vs.\ sampling & decoding & 500 & $-$2.1 [$-$7.1, +3.2]\,\% & 0.431 & not detected \\
Interaction & both & 500 & +8.9 [+2.6, +15.7]\,\% & 0.008 & \textbf{claimed} \\
\midrule
\multicolumn{6}{@{}l}{\emph{Main study, solved-problem length on the problems of each contrast (Holm over three)}} \\
WikiText vs.\ self traces & calibration & 391 & +93.3 [+79.8, +108.3]\,\% & $<$0.001 & agrees \\
Greedy vs.\ sampling & decoding & 466 & $-$0.4 [$-$5.2, +4.8]\,\% & 0.878 & agrees \\
Interaction & both & 347 & +0.5 [$-$4.6, +5.9]\,\% & 0.845 & agrees \\
\midrule
\multicolumn{6}{@{}l}{\emph{Second study (Amendment 3; Holm over three with T1)}} \\
T2: slope in the WikiText share & three mixtures & 386 & +61.5 [+51.5, +72.3]\,\%$^{a}$ & $<$0.001 & \textbf{claimed} \\
T3: segment count & new runs with inflation & 2 runs & +64.6 [+44.5, +86.2]\,\%$^{b}$ & $<$0.001 & \textbf{claimed} \\
\midrule
\multicolumn{6}{@{}l}{\emph{Weight-level error $R$ (Amendment 7; single test)}} \\
Rank correlation of $R$ and length & four sources, draws 0--1 & 288 & $\rho=+0.80$ & 0.167 & not claimed$^{c}$ \\
\bottomrule
\end{tabular}
}
\caption{Registered tests on other scales and units. ``Agrees'': same Holm decision and sign as in
Table~\ref{tab:tests}. The all-sample $C$ of draw~0 is not the five-draw gap of \S\ref{sec:resmain}, although both round to +74\%. $^{a}$Change from a 0\% to a 100\% WikiText share (least-squares slope over the three mixtures and the two endpoints). $^{b}$The smaller of the two runs. $^{c}$Claimed only at
$\rho=1$ (exact $p=1/24$).}
\label{tab:testsother}
\end{table*}

\begin{table*}[tp]
\centering\footnotesize
\setlength{\tabcolsep}{6pt}
\restablestretchfalse
\restable{\begin{tabular}{@{}lrll@{}}
\toprule
\textbf{Setting} & \textbf{$n$} & \textbf{Self traces} & \textbf{WikiText} \\
\midrule
\multicolumn{4}{@{}l}{\emph{\qwen{}, GPTQ, three bits, sampling}} \\
MATH-500, five draws & 313 & $-$2.9 [$-$11.5, +5.9] & +68.9 [+54.0, +85.3] \\
AIME & 44/11 & $-$6.6 [$-$13.5, $-$0.0] & -- \\
GSM8K & 1{,}180 & +45.5 [+39.9, +51.9] & +102.5 [+95.6, +109.6] \\
GPQA-Diamond & 93 & +17.9 [+10.1, +26.4] & +39.1 [+26.7, +53.1] \\
\midrule
\multicolumn{4}{@{}l}{\emph{\qwen{}, GPTQ, three bits, greedy}} \\
MATH-500 & 378 & $-$11.8 [$-$16.5, $-$6.5] & +70.6 [+59.7, +82.1] \\
AIME & 38/6 & +10.8 [+0.2, +20.8] & -- \\
GSM8K & 1{,}164 & +43.4 [+39.2, +47.6] & +106.1 [+99.3, +113.2] \\
GPQA-Diamond & 38 & +29.4 [+13.6, +48.8] & +53.3 [+24.6, +91.7] \\
\midrule
\multicolumn{4}{@{}l}{\emph{\qwen{}, MATH-500 by difficulty level, sampling, five draws}} \\
Level 1 & 37 & $-$7.4 [$-$21.6, +10.7] & +102.4 [+63.6, +150.2] \\
Level 2 & 78 & +1.8 [$-$13.9, +19.7] & +84.2 [+61.4, +112.0] \\
Level 3 & 80 & $-$5.7 [$-$14.7, +4.6] & +69.8 [+45.3, +100.9] \\
Level 4 & 72 & $-$1.8 [$-$14.8, +12.9] & +71.9 [+47.6, +100.7] \\
Level 5 & 46 & $-$3.7 [$-$14.9, +8.9] & +46.9 [+18.8, +80.8] \\
\midrule
\multicolumn{4}{@{}l}{\emph{Other quantizers and models, MATH-500, sampling}} \\
\qwen, GPTQ, four bits & 471 & +9.1 [+5.5, +13.1] & +14.4 [+10.1, +18.9] \\
\qwen, AWQ, three bits & 438 & +7.0 [+1.8, +12.4] & +5.3 [$-$0.2, +11.1] \\
\qwenh & 340 & +3.3 [$-$2.5, +9.7] & +152.9 [+133.6, +173.0] \\
\rone & 412 & +3.0 [$-$2.6, +9.0] & +27.8 [+20.3, +35.6] \\
\rone, draws 0--1 & 394 & +8.4 [$-$0.7, +19.2] & +23.3 [+14.2, +32.4] \\
\rone, AIME & 21 & $-$1.6 [$-$18.9, +21.3] & +21.7 [$-$0.6, +46.5] \\
\midrule
\multicolumn{4}{@{}l}{\emph{Calibration sources of Table~\ref{tab:e1}}} \\
 & & \textbf{MATH-500} ($n=288$) & \textbf{GSM8K} ($n=1{,}109$) \\
Self traces & & $-$3.1 [$-$11.3, +5.3] & +46.1 [+40.3, +52.6] \\
R1 traces & & +5.4 [$-$6.2, +17.8] & +68.4 [+62.8, +74.0] \\
Reference solutions & & +27.8 [+13.2, +44.9] & +116.6 [+109.9, +123.3] \\
Self chat traces & & +107.9 [+87.9, +131.3] & +208.6 [+197.4, +219.8] \\
WikiText in template & & +75.7 [+51.7, +104.6] & +140.3 [+132.7, +148.1] \\
WikiText & & +75.0 [+58.2, +93.4] & +105.5 [+98.8, +112.4] \\
\bottomrule
\end{tabular}
}
\caption{Lengths of Tables~\ref{tab:main}, \ref{tab:e1} and~\ref{tab:quant} with 95\% intervals (\%), on the $n$ problems that full
precision and every quantized model of the row solve (AIME of \qwen: each model with full precision). Intervals are two-stage over
draws and problems where a source has several draws. ``--'': fewer than 20 shared problems.}
\label{tab:mainci}
\end{table*}

\begin{table*}[tp]
\centering\footnotesize
\setlength{\tabcolsep}{4pt}
\restable{\begin{tabular}{@{}lrlrrrrrl@{}}
\toprule
 & & & \textbf{All-} & & & & \textbf{Loss/} & \\
\textbf{Calibration} & \textbf{$n$} & \textbf{Len.\ [95\% interval]} & \textbf{sample} & \textbf{Trunc.} & \textbf{Loop} & \textbf{Acc.} & \textbf{gain} & \textbf{Verdict} \\
 & & \textbf{(\%)} & \textbf{(\%)} & \textbf{(pts)} & \textbf{(\%)} & \textbf{(pts)} & \textbf{(\%)} & \\
\midrule
\multicolumn{9}{@{}l}{\textbf{\qwen, MATH-500}} \\
\multicolumn{9}{@{}l}{\emph{Full precision, repeated run}} \\
Sampling & 484 & $-$1.5 [$-$4.6, +1.8] & $-$1.6 & +0.2 & 0.0 & +0.0 & 1.0/1.0 & no inflation \\
Greedy & 488 & +0.2 [$-$2.4, +2.9] & $-$1.6 & $-$0.8 & 0.0 & +0.6 & 0.2/0.8 & no inflation \\
\multicolumn{9}{@{}l}{\emph{GPTQ, three bits, sampling}} \\
Self traces, draw 0 & 477 & $-$8.2 [$-$12.0, $-$4.1] & $-$7.5 & +0.0 & 0.2 & $-$1.4 & 2.4/1.0 & inconclusive \\
Self traces, draw 1 & 477 & +12.5 [+8.0, +17.0] & +12.3 & +0.2 & 0.4 & $-$1.2 & 2.4/1.2 & inflation \\
Self traces, draw 2 & 479 & $-$3.3 [$-$7.2, +0.7] & $-$3.0 & +0.4 & 0.2 & $-$1.2 & 2.0/0.8 & no inflation \\
Self traces, draw 3 & 475 & +6.6 [+2.1, +11.3] & +5.5 & +0.4 & 0.0 & $-$2.0 & 2.8/0.8 & inconclusive \\
Self traces, draw 4 & 476 & +11.4 [+7.2, +15.8] & +11.2 & +0.4 & 0.8 & $-$1.8 & 2.6/0.8 & inflation \\
WikiText, draw 0 & 392 & +70.9 [+59.6, +83.6] & +61.0 & +0.0 & 4.6 & $-$19.4 & 19.4/0.0 & inflation \\
WikiText, draw 1 & 392 & +86.5 [+74.3, +99.7] & +76.5 & +1.2 & 13.2 & $-$19.0 & 19.4/0.4 & inflation \\
WikiText, draw 2 & 401 & +67.2 [+56.1, +79.1] & +64.4 & +1.0 & 5.2 & $-$17.0 & 17.6/0.6 & inflation \\
WikiText, draw 3 & 397 & +66.5 [+55.2, +79.1] & +54.4 & +0.4 & 10.0 & $-$18.2 & 18.4/0.2 & inflation \\
WikiText, draw 4 & 397 & +56.4 [+46.1, +67.5] & +44.1 & $-$0.2 & 5.4 & $-$17.4 & 18.4/1.0 & inflation \\
R1 traces, draw 0 & 472 & +2.4 [$-$2.0, +7.0] & +3.1 & +0.4 & 0.2 & $-$2.4 & 3.4/1.0 & no inflation \\
R1 traces, draw 1 & 479 & +13.7 [+9.4, +18.1] & +14.0 & +1.0 & 0.6 & $-$1.4 & 2.0/0.6 & inflation \\
Reference solutions, draw 0 & 474 & +27.2 [+21.8, +32.9] & +24.6 & +0.2 & 0.4 & $-$2.0 & 3.0/1.0 & inflation \\
Reference solutions, draw 1 & 471 & +18.3 [+13.6, +23.0] & +17.3 & +0.4 & 1.4 & $-$3.2 & 3.6/0.4 & inflation \\
Self chat traces, draw 0 & 434 & +94.7 [+83.3, +106.9] & +75.2 & +0.8 & 3.2 & $-$10.4 & 11.0/0.6 & inflation \\
Self chat traces, draw 1 & 391 & +116.8 [+100.8, +134.3] & +92.1 & +1.2 & 4.2 & $-$19.2 & 19.6/0.4 & inflation \\
WikiText in template, draw 0 & 431 & +66.6 [+57.9, +76.2] & +65.6 & +3.0 & 5.0 & $-$11.2 & 11.6/0.4 & inflation \\
WikiText in template, draw 1 & 428 & +96.0 [+84.8, +107.4] & +84.8 & +2.6 & 7.2 & $-$11.8 & 12.2/0.4 & inflation \\
WikiText share 25\% & 474 & +3.7 [$-$0.5, +8.1] & +3.7 & +1.4 & 0.6 & $-$2.4 & 3.0/0.6 & no inflation \\
WikiText share 50\% & 474 & +4.1 [+0.3, +8.1] & +3.7 & +0.6 & 0.2 & $-$2.2 & 3.0/0.8 & no inflation \\
WikiText share 75\% & 475 & $-$7.1 [$-$11.2, $-$2.8] & $-$7.2 & +0.4 & 0.8 & $-$2.2 & 2.8/0.6 & inconclusive \\
Self traces, $T{=}0.3$ & 475 & $-$8.8 [$-$12.5, $-$4.8] & $-$7.8 & $-$0.2 & 1.0 & $-$1.4 & 2.6/1.2 & inconclusive \\
Self traces, $T{=}1.0$ & 477 & $-$6.1 [$-$9.9, $-$2.1] & $-$6.2 & $-$0.8 & 0.2 & $-$1.0 & 2.0/1.0 & inconclusive \\
\multicolumn{9}{@{}l}{\emph{GPTQ, three bits, greedy}} \\
Self traces, draw 0 & 476 & $-$9.3 [$-$13.1, $-$5.3] & $-$9.4 & $-$0.6 & 1.0 & $-$1.8 & 2.6/0.8 & inconclusive \\
Self traces, draw 1 & 480 & +9.7 [+5.9, +13.7] & +7.4 & $-$0.8 & 0.6 & $-$1.2 & 1.8/0.6 & inconclusive \\
Self traces, draw 2 & 477 & $-$6.7 [$-$10.1, $-$3.1] & $-$5.3 & +0.0 & 0.8 & $-$2.0 & 2.4/0.4 & inconclusive \\
WikiText, draw 0 & 380 & +69.5 [+58.4, +81.1] & +71.8 & +7.0 & 31.2 & $-$21.4 & 21.8/0.4 & inflation \\
WikiText, draw 1 & 375 & +83.5 [+71.6, +96.4] & +89.0 & +7.4 & 37.4 & $-$22.6 & 22.8/0.2 & inflation \\
WikiText, draw 2 & 400 & +65.5 [+55.5, +76.3] & +64.9 & +3.0 & 23.8 & $-$17.2 & 17.8/0.6 & inflation \\
\multicolumn{9}{@{}l}{\emph{GPTQ, four bits, sampling}} \\
Self traces & 480 & +7.9 [+4.3, +11.7] & +9.2 & +0.8 & 0.2 & $-$1.4 & 1.8/0.4 & inconclusive \\
WikiText & 475 & +14.8 [+10.6, +19.2] & +16.3 & +1.2 & 0.6 & $-$1.8 & 2.8/1.0 & inflation \\
\multicolumn{9}{@{}l}{\emph{AWQ, three bits, sampling}} \\
Self traces & 463 & +7.3 [+2.3, +12.8] & +5.5 & +0.0 & 0.6 & $-$4.6 & 5.2/0.6 & inconclusive \\
WikiText & 449 & +4.4 [$-$0.7, +10.2] & +4.3 & +0.0 & 0.4 & $-$7.2 & 8.0/0.8 & no inflation \\
\multicolumn{9}{@{}l}{\emph{KL-weighted GPTQ, three bits, sampling}} \\
Self traces & 478 & +1.1 [$-$2.9, +5.2] & +1.2 & +0.6 & 0.6 & $-$1.2 & 2.2/1.0 & no inflation \\
\multicolumn{9}{@{}l}{\emph{Round to nearest, three bits, sampling}} \\
No calibration data & 281 & +135.6 [+112.9, +160.3] & +138.1 & +19.8 & 34.8 & $-$41.6 & 41.6/0.0 & inflation \\
\bottomrule
\end{tabular}
}
\caption{Each \qwen{} run on MATH-500 against full precision with the same decoding rule, on the $n$ problems both
solve: length change, all-sample length, truncation and accuracy differences (points), loop rate, answer-level loss and
gain, and the verdict of \S\ref{sec:length}. First rows: a repeated full-precision run (noise floor). Loop: the same 64 tokens occur at least three times, without overlap, in the last 4,096. KL-weighted GPTQ is a variant from \shincitet{} that weights calibration tokens by their KL divergence from full precision.}
\label{tab:metrics}
\end{table*}

\begin{table*}[tp]
\centering\footnotesize
\setlength{\tabcolsep}{4pt}
\restable{\begin{tabular}{@{}lrlrrrrrl@{}}
\toprule
 & & & \textbf{All-} & & & & \textbf{Loss/} & \\
\textbf{Calibration} & \textbf{$n$} & \textbf{Len.\ [95\% interval]} & \textbf{sample} & \textbf{Trunc.} & \textbf{Loop} & \textbf{Acc.} & \textbf{gain} & \textbf{Verdict} \\
 & & \textbf{(\%)} & \textbf{(\%)} & \textbf{(pts)} & \textbf{(\%)} & \textbf{(pts)} & \textbf{(\%)} & \\
\midrule
\multicolumn{9}{@{}l}{\textbf{\qwenh, MATH-500}} \\
\multicolumn{9}{@{}l}{\emph{GPTQ, three bits, sampling}} \\
Self traces & 468 & +3.0 [$-$2.1, +8.3] & +1.8 & +0.0 & 0.8 & $-$1.0 & 2.4/1.4 & no inflation \\
WikiText & 344 & +150.5 [+131.5, +170.5] & +169.8 & +16.6 & 22.4 & $-$27.0 & 27.2/0.2 & inflation \\
\midrule
\multicolumn{9}{@{}l}{\textbf{\rone, MATH-500}} \\
\multicolumn{9}{@{}l}{\emph{Full precision, repeated run}} \\
Sampling & 446 & $-$1.5 [$-$7.3, +5.1] & $-$5.7 & +0.4 & 1.0 & +1.0 & 2.6/3.6 & no inflation \\
Greedy & 417 & +6.1 [+0.6, +11.6] & +8.2 & +1.0 & 10.0 & +0.6 & 4.4/5.0 & inconclusive \\
\multicolumn{9}{@{}l}{\emph{GPTQ, three bits, sampling}} \\
Self traces, draw 0 & 441 & +3.2 [$-$2.3, +9.2] & $-$3.2 & $-$0.2 & 1.2 & +0.4 & 3.6/4.0 & no inflation \\
Self traces, draw 1 & 438 & +12.1 [+5.7, +19.0] & +2.9 & +0.2 & 2.2 & $-$1.0 & 4.2/3.2 & inflation \\
WikiText, draw 0 & 420 & +28.9 [+21.1, +36.8] & +35.2 & +2.4 & 3.0 & $-$5.4 & 7.8/2.4 & inflation \\
WikiText, draw 1 & 420 & +22.3 [+14.3, +31.1] & +26.4 & +2.8 & 4.6 & $-$4.2 & 7.8/3.6 & inflation \\
NuminaMath traces & 440 & +15.5 [+8.7, +23.2] & +10.8 & +0.8 & 2.4 & $-$1.0 & 3.8/2.8 & inflation \\
\multicolumn{9}{@{}l}{\emph{GPTQ, three bits, greedy}} \\
Self traces & 402 & +8.0 [+0.6, +17.4] & +28.2 & +5.0 & 15.6 & $-$4.0 & 7.4/3.4 & inconclusive \\
\multicolumn{9}{@{}l}{\emph{GPTQ, four bits, sampling}} \\
Self traces & 448 & $-$0.8 [$-$5.4, +4.2] & $-$2.2 & +0.6 & 1.2 & +0.6 & 2.2/2.8 & no inflation \\
\midrule
\multicolumn{9}{@{}l}{\textbf{\ronesmall, MATH-500}} \\
\multicolumn{9}{@{}l}{\emph{GPTQ, three bits, sampling}} \\
NuminaMath traces & 342 & +7.1 [$-$4.4, +19.0] & +40.8 & +6.2 & 14.6 & $-$14.0 & 17.0/3.0 & inconclusive \\
\bottomrule
\end{tabular}
}
\caption{The other models on MATH-500, as in Table~\ref{tab:metrics}. Sampling repeat: new seeds; greedy repeat: 16
instead of 256 concurrent sequences.}
\label{tab:metricsmodels}
\end{table*}

\begin{table*}[tp]
\centering\footnotesize
\setlength{\tabcolsep}{4pt}
\restable{\begin{tabular}{@{}lrlrrrrl@{}}
\toprule
 & & & \textbf{All-} & & & & \\
\textbf{Calibration} & \textbf{$n$} & \textbf{Len.\ [95\% interval]} & \textbf{sample} & \textbf{Trunc.} & \textbf{Loop} & \textbf{Acc.} & \textbf{Verdict} \\
 & & \textbf{(\%)} & \textbf{(\%)} & \textbf{(pts)} & \textbf{(\%)} & \textbf{(pts)} & \\
\midrule
\multicolumn{8}{@{}l}{\textbf{\qwen, GSM8K}} \\
\multicolumn{8}{@{}l}{\emph{GPTQ, three bits, sampling}} \\
Self traces & 1{,}218 & +44.6 [+39.1, +50.6] & +42.1 & +0.0 & 0.6 & $-$1.8 & inflation \\
WikiText & 1{,}197 & +100.3 [+93.6, +107.2] & +94.9 & +0.0 & 2.2 & $-$3.2 & inflation \\
R1 traces & 1{,}219 & +67.4 [+61.8, +73.3] & +64.0 & +0.1 & 0.7 & $-$1.7 & inflation \\
Reference solutions & 1{,}216 & +112.8 [+106.3, +119.7] & +105.8 & +0.1 & 1.1 & $-$2.0 & inflation \\
Self chat traces & 1{,}211 & +195.7 [+184.8, +207.4] & +180.1 & +0.0 & 0.7 & $-$2.2 & inflation \\
WikiText in template & 1{,}193 & +133.5 [+125.7, +141.4] & +126.2 & +0.0 & 1.5 & $-$3.9 & inflation \\
\multicolumn{8}{@{}l}{\emph{GPTQ, three bits, greedy}} \\
Self traces & 1{,}219 & +43.2 [+39.0, +47.4] & +42.6 & +0.0 & 0.6 & $-$1.4 & inflation \\
WikiText & 1{,}184 & +102.8 [+96.0, +109.9] & +118.4 & +1.1 & 14.7 & $-$4.2 & inflation \\
\midrule
\multicolumn{8}{@{}l}{\textbf{\qwen, GPQA-Diamond}} \\
\multicolumn{8}{@{}l}{\emph{GPTQ, three bits, sampling}} \\
Self traces & 120 & +14.5 [+8.1, +21.4] & +8.8 & +1.4 & 1.9 & $-$16.9 & inflation \\
WikiText & 110 & +37.3 [+26.0, +50.4] & +37.9 & +9.3 & 12.8 & $-$27.9 & inflation \\
\multicolumn{8}{@{}l}{\emph{GPTQ, three bits, greedy}} \\
Self traces & 74 & +21.3 [+10.6, +33.5] & +10.3 & +0.5 & 8.6 & $-$19.7 & inflation \\
WikiText & 57 & +49.0 [+28.3, +74.8] & +75.5 & +23.2 & 66.7 & $-$28.3 & inflation \\
\midrule
\multicolumn{8}{@{}l}{\textbf{\qwen, AIME 2024+2025}} \\
\multicolumn{8}{@{}l}{\emph{GPTQ, three bits, sampling}} \\
Self traces & 44 & $-$6.6 [$-$13.5, $-$0.0] & $-$6.0 & $-$8.3 & 0.8 & $-$14.2 & inconclusive \\
WikiText & 11 & -- & +0.3 & $-$15.0 & 7.5 & $-$64.6 & -- \\
\multicolumn{8}{@{}l}{\emph{GPTQ, three bits, greedy}} \\
Self traces & 38 & +10.8 [+0.2, +20.8] & +4.4 & $-$6.7 & 1.7 & $-$13.3 & inflation \\
WikiText & 6 & -- & +17.9 & +10.0 & 56.7 & $-$68.3 & -- \\
\multicolumn{8}{@{}l}{\emph{GPTQ, four bits}} \\
Self traces, sampling & 49 & +0.1 [$-$4.1, +4.2] & +0.6 & +0.0 & 0.0 & $-$2.1 & no inflation \\
Self traces, greedy & 43 & +3.9 [$-$3.7, +11.7] & +2.5 & $-$1.7 & 0.0 & +0.0 & inconclusive \\
\multicolumn{8}{@{}l}{\emph{KL-weighted GPTQ, three bits, sampling}} \\
Self traces & 47 & +8.9 [+3.4, +14.8] & +5.3 & $-$4.2 & 0.8 & $-$12.5 & inconclusive \\
\midrule
\multicolumn{8}{@{}l}{\textbf{\rone, AIME 2024+2025}} \\
\multicolumn{8}{@{}l}{\emph{GPTQ, three bits, sampling}} \\
Self traces & 30 & $-$2.8 [$-$14.4, +11.6] & $-$0.1 & +1.7 & 9.2 & $-$7.5 & inconclusive \\
WikiText & 23 & +26.1 [+3.9, +50.7] & +21.7 & +6.2 & 12.5 & $-$17.1 & inflation \\
NuminaMath traces & 28 & +2.2 [$-$13.9, +20.9] & +10.4 & +5.4 & 8.8 & $-$7.5 & inconclusive \\
\multicolumn{8}{@{}l}{\emph{GPTQ, three bits, greedy}} \\
Self traces & 19 & -- & +17.7 & +11.7 & 60.0 & $-$13.3 & -- \\
WikiText & 13 & -- & +41.4 & +26.7 & 75.0 & $-$25.0 & -- \\
\bottomrule
\end{tabular}
}
\caption{Other benchmarks, as in Table~\ref{tab:metrics}; ``--'': fewer than 20 shared problems. AIME: 2024 and 2025,
four samples per problem under sampling.}
\label{tab:metricsother}
\end{table*}

\section{Additional Details}
\label{app:details}

\paragraph{Main results (\S\ref{sec:resmain})} Self traces give \rsv{cs-both-self-len} \rsv{cs-both-self-ci} on the
\rsv{cs-both-n} problems solved by full precision and all ten draws, and \rsv{cs-selfonly-self-len}
\rsv{cs-selfonly-self-ci} on the \rsv{cs-selfonly-n} problems solved by full precision and the five self draws. On the
all-sample scale of draw~0, $C$ and $I$ are claimed (Table~\ref{tab:testsother}). Both \qwen{} repeats of full precision are within $2\%$ of it; on \rone{} the greedy repeat alone is
\rsv{r1q7-greedy-rep}, close to its greedy effect with self traces (\rsv{r1q7-greedy-self}). On AIME under sampling,
WikiText truncates fewer outputs than full precision because most of its failures end inside the token budget with a
wrong answer (\rsv{aimetr-wiki-inbclosed} of \rsv{aimetr-wiki-wrong} wrong samples), whereas most full-precision failures
are truncated (\rsv{aimetr-bf-wrongtr} of \rsv{aimetr-bf-wrong}).

\paragraph{Difficulty and solved draws (\S\ref{sec:resmain})} On MATH level~1, WikiText gives \rsv{level1-wiki-len} at
\rsv{level1-wiki-acc}\% accuracy (full precision \rsv{level1-bf-acc}\%); its gap to self traces is \rsv{level1-gap-len}
\rsv{level1-gap-ci}. On level~5 it gives \rsv{level5-wiki-len} at \rsv{level5-wiki-acc}\% (\rsv{level5-bf-acc}\%). Grouped
by how many of the five WikiText draws solve a problem, the increase runs from \rsv{byk-min} (one draw, \rsv{byk-n1}
problems) to \rsv{byk-max} (three draws) and is \rsv{byk-len5} \rsv{byk-ci5} for the \rsv{byk-n5} problems that all five
solve; \rsv{byk-n0} problems that full precision solves are solved by no WikiText draw. These post hoc comparisons
condition on correct samples, which can favor short paths on problems a model rarely solves. They show that failures
alone do not explain the increase, not that the model is otherwise intact. On \rone{} the check cannot separate longer
reasoning from failure: WikiText gives $+2\%$ on level~1 and $+37\%$ on level~5, where it loses 14 points (draw~0).

\paragraph{Draws (\S\ref{sec:draws})} On the \drawN{} problems that full precision and all ten draws solve, the standard
deviation of $\Lm$ is \drawSDself{} between self draws, against a bootstrap standard error of \cellSEself{} for one run and a length change of \floorSamp{} for a repeated full-precision run (log scale).

\paragraph{Decoding (\S\ref{sec:decoding})} On MATH levels 4--5 (\mathHardN{} problems), $D$ is \rsv{dec-hard-pct}
\rsv{dec-hard-ci}. On AIME 2025 (\aimeN{} problems), the all-sample length of \qwen{} with self traces is \aimeGctir{} \aimeGci{}
under greedy decoding and \aimeSctir{} \aimeSci{} under sampling ($D$: \rsv{dec-aime25-pct} \rsv{dec-aime25-ci}; both
years: \rsv{dec-aimeall-pct} \rsv{dec-aimeall-ci}). On \rone{},
the all-sample length with self traces also rises under greedy decoding, on MATH-500 ($+28.2\%$ against $-3.2\%$) and on
AIME ($+17.7\%$ against $-0.1\%$), with loops in $15.6\%$ and $60.0\%$ of its greedy outputs; its solved-problem length has
too few shared AIME problems to tell (\rsv{v9-h2-r1q7-n}).

\paragraph{Format and content (\S\ref{sec:property})} Amendment~4 also fixed a descriptive $2\times2$ over the four
sources that the model did not write. On the \rsv{x22-n} problems that every source solves, the reasoning format gives \rsv{x22-F-pct}
\rsv{x22-F-ci} on average, math content \rsv{x22-C-pct} \rsv{x22-C-ci}, and their interaction \rsv{x22-I-pct} \rsv{x22-I-ci} (two-stage intervals; \rsv{x22-I-cip} when only problems are resampled). Post hoc, on the problems that both sources of a pair solve, reference solutions give \rsv{ph-hs-pct} longer reasoning than self traces (\rsv{ph-hs-n} problems) and \rsv{ph-hr-pct} longer than R1 traces (\rsv{ph-hr-n} problems; \rsv{ph-hr-d0} in draw~0 and \rsv{ph-hr-d1} in draw~1, each on its own problems); the second is inside the \rsv{mg-22-inc} margin for two against two draws.

\paragraph{Segments (\S\ref{sec:mech})} The markers are \emph{wait}, \emph{hmm}, \emph{hold on}, \emph{alternatively},
\emph{on second thought} and \emph{let me} with \emph{double-check}, \emph{verify}, \emph{re-check}, \emph{re-examine} or
\emph{reconsider}, at the start of a sentence or paragraph, also after a word such as \emph{but} or \emph{so}. With $\bar n$ the mean number of characters and $\bar s$ the mean number of
segments over the correct samples of $\Pstar$, $\log(\bar n_c/\bar n_{\mathrm{full}})$ is exactly the sum of
$\Lm_{\mathrm{seg}}=\log(\bar s_c/\bar s_{\mathrm{full}})$ and the log ratio of the mean segment lengths
(Figure~\ref{fig:decomp}). T3 asks whether $\Lm_{\mathrm{seg}}$ is positive in every new run with the verdict inflation:
\rone{} with WikiText (\rsv{v9-s2seg-r1q7-wiki}) and round to nearest (\rsv{v9-s2seg-q4b-rtn}). It is claimed, but runs
without inflation also gain segments (25\% WikiText \rsv{v9-s2seg-q4b-mix25}, 50\% \rsv{v9-s2seg-q4b-mix50}; four bits,
self traces \rsv{v9-mech-w4self-seg}). With self traces and WikiText on GSM8K, segment counts rise by $125\%$ to $206\%$ and segments are $18\%$ to $32\%$ shorter. On GPQA-Diamond under sampling, WikiText gives $-38.8\%$ [$-45.5$, $-30.9$] segments, each $137.3\%$ longer; self traces give $+27.7\%$ segments, each $7.3\%$ shorter. Segment counts of full-precision \qwen{} on AIME were not stored, so its AIME runs are left out.

\paragraph{GPQA-Diamond and chance (\S\ref{sec:general})} GPQA-Diamond has four options, so a problem can enter the
solved set by chance. On the \rsv{gpqa-sens-n} problems that full precision solves in at least three of four samples, the
WikiText excess is \rsv{gpqa-sens-C} \rsv{gpqa-sens-C-ci}.

\paragraph{Earlier reports (\S\ref{sec:intro}, \S\ref{sec:discussion})} Our greedy self-trace run gives \aimeGctir{} on AIME 2025 against the $+19.2\%$ of \citet{lian2026quantizationinflates} and \rsv{prior-gpqa-ctir}
\rsv{prior-gpqa-ci} on GPQA-Diamond against $+14.3\%$, both inside our intervals; on GSM8K, \rsv{prior-gsm8k-ctir}
\rsv{prior-gsm8k-ci} lies above their $+27.8\%$ (about 100 questions, no interval). Our sampling run on AIME 2025
(\aimeSctir) agrees with the $+3.1\%$ of \pilot{}, but this is not independent evidence, because draw~0 reuses the
calibration windows of that report.

\paragraph{Earlier hypotheses}\label{app:hyp} On AIME, H0 is not supported: with self traces and sampling neither model
inflates (\rone{} $-2.8\%$ [$-14.4$, $+11.6$], \qwen{} $-6.6\%$ [$-13.5$, $-0.0$]). H1 holds on \rone{}
(\rsv{v9-h1-r1q7-pc} \rsv{v9-h1-r1q7-ci}, \rsv{v9-h1-r1q7-n} problems) but not on \qwen{} (\rsv{v9-h1-q4b-pc}
\rsv{v9-h1-q4b-ci}, \rsv{v9-h1-q4b-n} problems). H2 holds on \qwen{} (\rsv{v9-h2-q4b-pc} \rsv{v9-h2-q4b-ci},
\rsv{v9-h2-q4b-n} problems) but not on \rone{} (\rsv{v9-h2-r1q7-pc} \rsv{v9-h2-r1q7-ci}, \rsv{v9-h2-r1q7-n} problems).
For H4, a correct candidate answer followed by a wrong final answer is rare on the math benchmarks, at most $3.4\%$ of the samples of any run. On GPQA-Diamond, where a candidate is one of four letters, the share is $6.1\%$ (full precision) to $17.0\%$ (WikiText).

\section{Additional Results}
\label{app:more}

\paragraph{Divergence and perplexity (\S\ref{sec:mech})} The token-level KL divergence from full precision, averaged over 64 full-precision MATH-500 outputs, rises with length within \qwen{} ($\rho=+0.69$, one-sided permutation $p=0.008$, twelve configurations). It only reflects the calibration source: the source label alone gives $\rho=+0.86$, and the five self draws have divergences of 0.090--0.095 at lengths from $-8.2\%$ to $+12.5\%$. The WikiText-2 perplexity ratio runs the other way ($\rho=-0.66$), because it favors WikiText-calibrated models.

\paragraph{Weight-level error $R$ (\S\ref{sec:mech})} Amendment~7 fixed in advance a test of $R$, the output error of the
quantized weights on held-out reasoning activations relative to the output energy, summed over the 252 linear layers. Every WikiText draw has a larger $R$ than every self draw, but over the four sources of \S\ref{sec:calib} the rank correlation of $R$ with length is \rsv{r7-rho} ($p=\rsv{r7-p}$), short of the perfect ordering that the test requires
(Table~\ref{tab:testsother}), so $R$ adds no evidence beyond the calibration source.

\paragraph{Serving cost (\S\ref{sec:discussion})} Bytes read per correct answer are $\sum_{\text{samples}}[nW/b+K
n(n+1)/2]$ divided by the number of correct samples, with $n$ generated tokens, $W$ weight bytes (three bits: 3.25 bits
per weight with group scales and zeros), $b$ the batch size and $K=147{,}456$ bytes of KV cache per token (\qwen,
MATH-500, sampling, draw~0). At batch 1 and 256, the ratios to full precision are \rsv{serve-samp-W3-wiki-b1} and \rsv{serve-samp-W3-wiki-b256} with WikiText, and \rsv{serve-samp-W3-self-b1} and \rsv{serve-samp-W3-self-b256} with self traces, whose draw~0 is the shortest of five.

\paragraph{Answer-level risk (\S\ref{sec:discussion})} Following \citet{lee2026redline}, a \emph{loss} is a problem that
full precision solves and the quantized model fails. On MATH-500 (recommended sampling only, 500 problems), a configuration passes if an
exact binomial test rejects a loss rate of at least $\alpha$, corrected across the configurations of a model with Holm's
procedure at level 0.10. At $\alpha=0.10$, the \rsv{v20-risk-pass} configurations that pass lose at most \rsv{v20-risk-pass-max} problems and the \rsv{v20-risk-fail} that fail lose at least \rsv{v20-risk-fail-min} (losses: Tables~\ref{tab:metrics} and~\ref{tab:metricsmodels}). The five configurations of the second study, which the registered rule covers, were added after unblinding and change no earlier decision. Repeated calibration draws are not candidates, and neither are the runs of Amendments 4 to 10, as their registrations state.

\end{document}